\documentclass[11pt,a4paper]{article}

\usepackage[T1]{fontenc}
\usepackage[utf8]{inputenc}
\usepackage{lmodern}
\usepackage[margin=2.5cm]{geometry}
\usepackage{amsmath,amssymb,amsthm}
\usepackage{booktabs}
\usepackage{xcolor}
\usepackage{pgfplots}
\pgfplotsset{compat=1.15}
\usepackage[font=small,labelfont=bf]{caption}
\usepackage{enumitem}
\usepackage[round,sort&compress]{natbib}
\usepackage{microtype}
\usepackage[colorlinks=true,linkcolor=black,citecolor=black,urlcolor=black]{hyperref}

\definecolor{notec}{HTML}{B03A2E}

\definecolor{cA}{HTML}{2A78D6}
\definecolor{cB}{HTML}{EB6834}
\definecolor{cC}{HTML}{1BAF7A}
\definecolor{cD}{HTML}{EDA100}
\definecolor{cE}{HTML}{E87BA4}
\definecolor{gridc}{HTML}{E1E0D9}
\definecolor{axisc}{HTML}{898781}

\newcommand{\tr}{\operatorname{tr}}
\newcommand{\E}{\mathbb{E}}
\newcommand{\NC}{NC}
\newcommand{\HK}{HK}
\newcommand{\pers}{\operatorname{pers}}
\newtheorem{lemma}{Lemma}
\newtheorem{proposition}[lemma]{Proposition}

\title{Why centroids starve: the averaging bias behind\\ dead-cluster revival in moving-average $k$-means}
\author{Davide Moroni\thanks{Institute of Information Science and Technologies (ISTI),
National Research Council of Italy (CNR), Pisa, Italy.}
\and Maria Antonietta Pascali\footnotemark[1]}
\date{5 December 2026}

\begin{document}
\maketitle

\begin{abstract}
On embedding benchmarks, e-means reaches the loss of 25 Lloyd iterations in under three passes, but relies on dead-cluster revival:
mini-batch $k$-means with exponential averaging can leave centroids with few assigned points on fixed data.
We study a feedback mechanism behind this starvation. For independent observations and fixed weights, a centroid of effective size $m$
inflates expected squared distances to new rows by $\mathrm{tr}(\Sigma)/m$, where $\Sigma$ is the covariance.
With forgetting, a stationary approximation links effective sample size to occupancy.
Poorly averaged centroids can then lose further assignments when memory is short relative to effective dimension.
Without revival, 13.6, 28.7 and 36.5\% of 16,384 centroids end starved (below 5\% of mean cluster size)
on SIFT1M, DEEP1M and SPACEV-1M, versus under 0.5\% for Lloyd.
Weighting distances by Hartigan's factor $m/(m+1)$ cancels this effect when averaging over independent new rows
and centroid estimates from the same population.
At this setting, the weighted rule leaves none starved without revival; at three passes, losses are 0.3--0.4\%
lower in training and 0.1--0.2\% on held-out data than e-means with its original mass-based revival.
Gains persist on DEEP with 65,536 and 262,144 centroids.
The rule also avoids the revival-induced damage seen on low-dimensional tabular data.
Cost-based revival reaches lower held-out loss than the weighted rule on DEEP1M and SPACEV-1M (not on SIFT1M);
PISCES also does so on DEEP1M. The weighted rule offers a revival-free alternative.
A delete--insert certificate bounds loss increases using deletion costs.
On DEEP1M, after Lloyd refinement, codebooks from seven methods connect to codebooks 0.06--3.2\% lower
along paths rising at most $1.6\times10^{-4}$ of their initial loss.
Numerical checks support a zero-dimensional persistence bound below $10^{-6}$ of the loss for nearby Hartigan minima.
\end{abstract}

\noindent\textbf{Keywords:} $k$-means; mini-batch clustering; exponential moving average;
dead clusters; Hartigan's method; high dimension; loss landscape; persistent homology;
vector quantisation.

\section{Introduction}

Partitioning $n$ vectors into $k$ clusters by $k$-means is a basic step of vector search,
quantisation and data curation. At the scale of embedding collections, computational work is
often described in passes over the data. Lloyd's algorithm \citep{lloyd1982least} alternates
full-data assignment and centroid updates. Mini-batch variants
\citep{bottou1995convergence,sculley2010web} reduce the work per update, with final loss depending
on the update schedule and sampling scheme.

e-means \citep{bessa2026emeans} uses exponential moving averages of per-cluster sums and
counts to update centroids. Two fitted scaling laws determine its batch size and step.
It re-seeds \emph{dead} clusters by splitting populous ones. On a range of embedding data
sets, its first version reaches lower loss than 25 Lloyd iterations in 1.4 to 2.6 passes, and
its second version, of 27~November 2026, in 0.7 to 1.6. Its implementation
is included in Faiss \citep{douze2024faiss}. The two versions share the update, the initial
counts, the schedule and the scaling laws. They differ in revival: the first selects the clusters
to re-seed by their decayed count (mass-based revival), the second by an estimate of the cost of
removing them (cost-based revival). Unless stated otherwise, e-means denotes here the first
version, as implemented in Faiss release 1.16.0; Section~\ref{sec:others} evaluates cost-based
revival.

The e-means authors' ablation identifies revival as the most influential component at the
reference setting. On DEEP1M with $k = 16{,}384$, removing it raises the test error by
2.24\,\% in the first version and by 2.62\,\% in the second.
This is the largest increase among the component removals reported at that setting.
Without revival, 26\,\% of the clusters end with fewer than ten points in the first version
and 32\,\% in the second
\citep[Table~1 of both versions; Appendix~H of the first, Appendix~J of the second]{bessa2026emeans}.
For the standard algorithm, both versions describe the event, a cluster that stops receiving
points, without proposing a cause. The results establish the importance of
revival in those experiments. They leave open why clusters lose their assignments.

Within three weeks of the e-means preprint, a series of works modified revival or worked
around it. Proposed
changes included a split along the donor's principal axis \citep{aryan2026pisces}, a
distance condition and a net-gain rule for removal \citep{weiss2026small,weiss2026revive},
and cost-based revival in the library \citep{cabannes2026costrevival}. Other works gave
counterexamples in which revival destroys an optimal solution
\citep{assylbekov2026counterexamples}, applied Hartigan's assignment rule with a warm start
\citep{monteiro2026hmeans}, or confined revival to a first pass in a fuzzy variant
\citep{tiwari2026fuzzy}. Two recurring observations are that removed clusters are often
redundant on the embedding benchmarks examined, whereas on data with small isolated
groups, removal can discard useful centroids and increase distortion
\citep{weiss2026small,sahai2026rare}.

We examine a specific mechanism behind starvation on a fixed data set: feedback between a
centroid's effective sample size and nearest-centroid assignment. In the embedding experiments
reported here, Lloyd's algorithm from the same starting centroids produces far fewer starved
clusters. Low occupancy alone does not distinguish this failure from a genuinely small cluster.
These questions also arise in vector-quantised models. An exponential-moving-average
codebook update is described as an alternative in the vector-quantised variational
autoencoder (VQ-VAE). Subsequent systems use resets or re-estimation to handle unused
codes \citep{vandenoord2017neural,dhariwal2020jukebox,zheng2023online}.

\paragraph{The proposed mechanism.} Nearest-centroid assignment compares squared distances to
centroids that are themselves estimates. Under independent sampling, a centroid averaged from
$m$ points of a population with covariance $\Sigma$ lies at an expected squared distance
$\tr\Sigma/m$ from the population mean. The expected squared distance of an independent new
point to it is inflated by that amount. For weighted averages, the same identity uses the
effective sample size when weights are fixed independently of the observations. For sufficiently
large clusters this contribution can be small in Lloyd's algorithm; its size need not be the
same across clusters.

For moving-average updates, we use a mean-field approximation with fixed cluster shares.
In this approximation, effective sample size is proportional to the share of a short
sampling window falling into each cell. A centroid that loses assignments can then become
less precisely estimated, incur a larger expected distance penalty and lose further
assignments. The model predicts that
susceptibility to this feedback depends on effective dimension $D$ relative to effective sample
size $m$. Its extension to changing cells and reused observations is tested empirically rather
than established by the independent-sample identity.

\paragraph{Loss barriers and persistence.} One interpretation of e-means' advantage over Lloyd's
algorithm is that noisy mini-batch updates can leave local minima in which deterministic
descent remains trapped.\footnote{This is the account given on the
project page of e-means, \url{https://e-means.github.io}, seen on 24 November 2026.}
This motivates asking how far the training loss must rise to connect a tested codebook to
a lower-loss configuration. Sublevel sets collect codebooks whose loss lies at or below a chosen
threshold. Their connectivity determines whether codebooks can be joined without exceeding
that threshold.

For a strict local minimum, escape depth is the least loss rise needed to reach a lower-loss
codebook. If its loss differs from those of all other minima, this depth equals the length
of its zero-dimensional persistence interval \citep{edelsbrunner2002topological}.
Equal minimum values require a convention for assigning intervals, but an upper bound on
escape depth still bounds the associated interval length. Deletion cost connects this
description to starvation: a centroid serving few rows may be cheap to move when its rows
have nearly as good alternative assignments. We construct certified paths from the tested
codebooks to codebooks of lower loss and obtain conditional persistence bounds for nearby
Hartigan minima identified numerically.

\paragraph{Contributions.}
\begin{enumerate}[leftmargin=*,itemsep=2pt,topsep=3pt]
\item \emph{A model of the feedback} (Section~\ref{sec:mechanism}). We derive the independent-sample
bias and the effective sample size of a weighted centroid. A linearised feedback model
predicts unstable occupancy when effective sample size is below the order of $D$. In the
tested synthetic mixtures of known $D$, no centroid ends starved for $D \le 8$; starvation
is substantial at $D \ge 32$ below a critical window.

\item \emph{Measurements on real embeddings using the e-means implementation}
(Sections~\ref{sec:starvation}--\ref{sec:twobytwo}). In the DEEP1M controls, full-data statistics
remove the excess starvation observed under mini-batch sampling. Most starvation traces to
the first update, which leaves three centroids in ten as single data rows. Later accumulation
of starvation responds to the averaging window as the model predicts. For the original
nearest-centroid rule at these settings, the gain over Lloyd's algorithm requires both
sampling noise and revival. Across the three embedding sets, larger estimated $D$ is
accompanied by a larger starved fraction (Section~\ref{sec:sets}).

\item \emph{An assignment correction motivated by the mechanism}
(Sections~\ref{sec:hk}--\ref{sec:lowd}). We weight assignment costs by Hartigan's join factor
$m/(m+1)$, with $m$ the effective sample size. Under the independent-sampling model, this
weighting cancels the sample-size effect when the cost is averaged over both the centroid
estimate and an independent new row from the same population. At the reference setting, the weighted rule
leaves no centroid starved on the three embedding sets without revival. Its loss is lower
than that of e-means with the mass-based revival of its first version on DEEP at $k = 16{,}384$,
$65{,}536$ and $262{,}144$, and on two further embedding sets. In the tabular configurations
studied, the revival-free rule avoids the damage observed with mass-based revival.

The cost-based revival that entered the library while this work was being written reaches
lower loss than the weighted rule on DEEP1M and SPACEV-1M. On SIFT1M, the median relative
differences between these methods are within 0.1\,\% (Section~\ref{sec:others}).

\item \emph{Certified paths and persistence bounds} (Section~\ref{sec:depth}). A delete--insert
lemma gives explicit paths in the sublevel sets of the $k$-means loss. It provides upper
bounds on path barriers and, under the stated local-minimum conditions, on persistence.
We validate the certificate against exact merge trees in one dimension. On DEEP1M, after
Lloyd refinement, codebooks from seven methods are joined to codebooks 0.06 to 3.2\,\% lower
through certified barriers of at most $1.6\times10^{-4}$ of the starting loss. For the
nearby Hartigan minima, the bars are shorter than $10^{-6}$ of the loss, conditional on
the numerical identification and its qualifications in that section.
\end{enumerate}

\paragraph{Scope.} This paper studies why centroids starve in moving-average $k$-means and how
centroid relocation connects codebooks within the loss landscape. Its contribution combines
analytical and geometric results with empirical tests.
The technical ingredients are known: Hartigan's rule \citep{hartigan1979as136}, its use inside
e-means \citep{monteiro2026hmeans}, and the bias of distances to centroids estimated from few
points in high dimension \citep{chan2009scale}. We connect these ingredients through a specific
feedback mechanism and test its predictions empirically. Weighting by effective sample size
provides an intervention motivated by that model; the experiments do not establish it as
unique or empirically optimal. Constructive certificates complement the analysis by bounding
barriers in the $k$-means loss.

The certificates of Section~\ref{sec:depth} establish explicit paths with small loss increases.
For nearby Hartigan minima, they also bound persistence under the numerical identification
described there. The bounds are one-sided: they give no lower bounds on escape depth and
do not show that training algorithms find or efficiently traverse these paths.

The central empirical comparison spans three embedding data sets. Experiments with larger
$k$, comparisons with PISCES and h-means, and the embedding-scale bounds of
Section~\ref{sec:depth} concern DEEP only. Cost-based revival is also evaluated on the other
embedding sets and on tabular data. Estimates of effective dimension depend on the estimator
and on which clusters are included. We do not claim a training-time advantage. Throughout,
we distinguish derivations, measurements under specified conditions, and conjectures.

\section{Background and related work}

\subsection{e-means}\label{sec:emeans}

Let $c_1,\dots,c_k$ be the centroids. e-means keeps for each a decayed count $N_j$ and a decayed
sum $S_j$, with $c_j = S_j / N_j$. A mini-batch of $B$ rows is assigned to the nearest centroids;
if $n_j$ rows with sum $s_j$ fall to centroid $j$,
\begin{equation}\label{eq:ema}
N_j \leftarrow (1-\alpha_t)\,N_j + \alpha_t\, n_j, \qquad
S_j \leftarrow (1-\alpha_t)\,S_j + \alpha_t\, s_j .
\end{equation}
Batches are drawn from a fresh shuffle of the data at each epoch. The step $\alpha_t$ decreases
from $\alpha_0$ along a cosine schedule, and $B$ and $\alpha_0$ are given by power laws in $n$, $k$
and the number $T$ of epochs. At the ablation setting reported for e-means \citep{bessa2026emeans}
($n = 10^6$, $k = 16{,}384$,
$T = 3$) the laws give $B = 65{,}536$, that is four rows per centroid per batch on average,
$\alpha_0 = 0.36$ and 48 updates. Three further details matter below.
\begin{itemize}[leftmargin=*,itemsep=1pt,topsep=2pt]
\item \emph{Cold start.} The counts start at $10^{-10}$ in the paper ($2^{-16}$ in the library).
A centroid receiving points in the first batch becomes approximately their mean; one receiving
none retains its starting position.
\item \emph{Revival.} In the first version and in release 1.16.0, every five updates, each
cluster with $N_j$ below a tenth of the mean count
is re-created by splitting a populous donor cluster. The second version replaces this rule
(Section~\ref{sec:followups}).
\item \emph{Closing.} The final centroids are the means of the last epoch's assignments.
\end{itemize}
These sums and counts are sufficient statistics computed from hard assignments and updated
with forgetting. This structure is related to incremental and online expectation-maximisation
(EM), which update expected sufficient statistics \citep{neal1998view,cappe2009online}.
The same sum-and-count recursions appear in the alternative exponential-moving-average (EMA)
codebook update described for the vector-quantised variational autoencoder (VQ-VAE)
\citep{vandenoord2017neural}.

\subsection{Follow-ups to e-means}\label{sec:followups}

PISCES \citep{aryan2026pisces} places the two children of a split at the Gaussian half-means
along the donor's principal axis, chooses the donor by the estimated distortion a split removes,
and revives at every batch early in the run. It reports a test error 0.27\,\% below e-means at three epochs on
DEEP1M and a codebook that admits about six times fewer profitable split--merge moves. It notes
that the count deciding which clusters are dead is a noisy, Poisson-like quantity when a batch
carries one row per cluster on average. This analysis concerns noise in the revival criterion;
it does not derive the feedback between centroid effective sample size and assignment.
\citet{weiss2026small} adds a distance condition to removal and shows that count-based revival
hurts on tabular data sets with small isolated groups, among them Covertype, KDD Cup~99 and
Shuttle; a subsequent proposal implements a net-gain rule \citep{weiss2026revive}.
\citet{assylbekov2026counterexamples} constructs examples of intrinsic dimension one in which
mass-based revival destroys a globally optimal solution, with an unbounded loss ratio, and in
which forgetting alone leads to a worse fixed point than Lloyd's. Fuzzy e-means \citep{tiwari2026fuzzy} carries the optimiser to
fuzzy $c$-means and keeps revival only in a first pass with hard assignments, because relocation by mass might remove the centroids of small distant groups. It notes that this gives up
the benefit of revival where clusters do die.

The library has also steadily evolved. Release 1.16.0 switched revival off by default in one and two dimensions \citep{bessa2026faiss5854}, while a proposal for separation-based revival remained open when checked \citep{sahai2026optin}. Subsequent main-branch updates introduced cost-based
revival \citep{cabannes2026costrevival}: for each cluster, the algorithm maintains a moving average of the sum, over its rows, of the gap between the squared distances to the
second-nearest and nearest centroids---an estimate of what removing the centroid would cost.
Every five updates it frees clusters below $0.3$ of the median estimate and splits donors along
a running principal axis (which also replaces the small perturbation used for mass-based splits
in release 1.16.0). A follow-up condition restricts movement to cases in which the donor's split
gain exceeds the candidate's removal cost \citep{bessa2026faiss5975}, addressing failures on
well-separated Gaussian mixtures while remaining within 0.19\,\% on real data.\footnote{At the
snapshots checked on 24~November 2026 (commit \texttt{6074b69e}, after the 22~November merge in
commit \texttt{16a95d63}) and 29~November 2026 (commit \texttt{b14b3d69}, which includes the
25~November net-gain condition), release 1.16.0 remained the latest release and contained
neither rule; on the main branch, cost-based revival is the default across exhaustive e-means
classes, with a numeric threshold selecting the mass-based rule. Release 1.16.1, of
4~December 2026, contains both rules, with cost-based revival as the default. By a comparison
of the code, the revival of its standard e-means classes is that of commit \texttt{b14b3d69};
we did not rerun experiments with that release.} The second version of the
e-means paper (27~November 2026) describes this cost-based revival, with the follow-up
condition, as the revival of e-means, and credits \citet{weiss2026small} with showing that the
mass-based rule removes small clusters that are not redundant. On DEEP1M with $k = 16{,}384$ it
reports a test error 0.26\,\% below that obtained with the revival of the first version
\citep[Appendix~J]{bessa2026emeans}. The same version introduces a balanced variant, which adds a
learned bias per cluster to the squared distance to equalise cluster sizes and keeps the
mass-based test. For this variant run without its cap on the points that a cluster takes from
a batch, the authors note that an
early batch can send many points to one cluster, which then absorbs its neighbours. The bias of
the variant is additive and enforces a size constraint; the factor studied here
is multiplicative and follows from the estimation error of the centroid. Apart from this
variant, none of these changes appear to touch
the cold start, the batch law or the assignment, which remains nearest-centroid. Unless stated
otherwise, our runs use release 1.16.0 with mass-based revival and an explicit threshold;
Section~\ref{sec:others} evaluates both main-branch cost-based rules.

h-means \citep{monteiro2026hmeans} is the closest precedent for our assignment correction. It
combines the e-means update with Hartigan's rule, a hierarchical warm start that sets the initial
counts at their
estimated stationary scale, and optional exact Hartigan passes at the end. Inside the
moving-average passes its rule uses the population estimate $N_j\,n/B$ as cluster size and acts
from the second pass on. Revival
is kept in every configuration it reports. Its reported training-loss gains are largest below
20 points per cluster. We isolate the assignment weight from the other ingredients, motivate
effective sample size through an independent-sampling calculation, and test
whether revival is still needed (Sections~\ref{sec:hk}--\ref{sec:others}).

\subsection{Dead units and their remedies}

Units that never win have long been studied in competitive learning.
\citet{rumelhart1985feature} observed them and proposed thresholds that rise with wins; the ``conscience'' of
\citet{desieno1988adding} adds to the squared distance a penalty proportional to the excess
of a unit's win frequency over $1/k$, and frequency-sensitive competitive learning
\citep{ahalt1990competitive} multiplies the distortion by the unit's cumulative win count.
Both modify assignment to promote the use of underutilised units. Frequency-sensitive learning
also seeks to reduce distortion; its weight grows without bound with the count, whereas
Hartigan's factor tends to one. Our weight is calibrated to centroid estimation variance through
effective sample size. In vector quantiser design, LBG-U and the enhanced LBG move low-utility
codewords to high-distortion cells \citep{fritzke1997lbgu,patane2001enhanced}; swap, split--merge
and fission--fusion moves do the same for $k$-means
\citep{kanungo2004local,franti2018efficiency,capo2022efficient,hong2025geometric}. Revival
belongs to this family. In vector-quantised models, remedies include restarting unused codes
and periodically re-estimating the codebook from recent encoder outputs
\citep{dhariwal2020jukebox,lancucki2020robust,zheng2023online}. Codebook collapse has also been
attributed to the mismatch between the codes and the drifting outputs of the encoder
\citep{huh2023straightening,lu2026beyond}. In this context, e-means uses fixed data, allowing starvation to be
studied without encoder drift.

\subsection{The bias of distances to estimated centroids}

In the high-dimension, low-sample-size setting, \citet{chan2009scale} show that distance-based
classifiers favour the class with the smaller scale term, which for the centroid rule is
$\tr(\Sigma_c)/m_c$ with $m_c$ the training size of class $c$; they subtract an estimate of it
(see also \citealp{hall2005geometric,aoshima2014distance}). The sign depends on whether a point
contributes to the estimated centroid. Under independent sampling from a fixed population,
the expected squared distance from a point to the centroid of $n$ points is $1-1/n$ times the
total population variance if the point is one of the $n$, and $1+1/n$ times if it is independent
of that sample. \citet{slonim2013hartigan} use this distinction to show that, in suitable
high-dimensional settings, every random partition can be a fixed point of Lloyd's algorithm.
\citet{lederman2026catastrophic} establish an analogous failure for a mixture of two isotropic
Gaussians in a specified high-dimensional, high-noise regime, and show that Hartigan's algorithm
avoids incorrect fixed points under their assumptions. These results concern batch algorithms,
where a point contributes to its own centroid and self-inclusion can favour staying in its
current cluster. Early in a mini-batch run, an incoming point may instead be approximated as
independent of the centroid estimate. The term is then $\tr\Sigma/m$ with $m$ unequal across
centroids, which can favour the better-averaged centroid. This preference is related to the
geometry underlying hubness, where points nearer the local mean are the nearest neighbours of
many \citep{radovanovic2010hubs,tomasev2014role}.

\subsection{Hartigan's rule}

\citet{hartigan1975clustering} and \citet{hartigan1979as136} move a point $x$ from cluster $a$
to cluster $b$ when
\begin{equation}\label{eq:hartigan}
\frac{n_b}{n_b+1}\,\lVert x - c_b\rVert^2 \;<\; \frac{n_a}{n_a-1}\,\lVert x - c_a\rVert^2 ,
\end{equation}
which is the exact condition for the sum of squares to decrease when the centroids are cluster
means and the source cluster contains more than one point. Its fixed points are a subset
of Lloyd's \citep{telgarsky2010hartigan}, and it has been repeatedly found to reach lower losses
\citep{slonim2013hartigan,clement2026effective}. A batched implementation runs the exact algorithm
substantially faster than earlier solvers on larger data sets, while finding sums of squares
close to Elkan's exact Lloyd-type solver on dense data with at most 128 clusters
\citep{raff2026batched}.
A larger advantage when clusters are small is also reported for h-means \citep{monteiro2026hmeans}.
The left-hand factor in \eqref{eq:hartigan} is the one we use.

\subsection{Online \texorpdfstring{$k$}{k}-means and competitive learning}

The running-mean forms of MacQueen's and Bottou and Bengio's online $k$-means and Sculley's
mini-batch version use a per-centre step $1/n_j$, so that each centroid is the mean of everything
it has received
\citep{macqueen1967some,bottou1995convergence,sculley2010web}. Convergence properties have been
studied for stochastic and mini-batch variants \citep{tang2017convergence,schwartzman2023minibatch}.
The statistical physics of on-line competitive learning \citep{biehl1997dynamics} gives exact
dynamics in the limit of
infinite dimension and finds plateaus on which two prototypes stay unspecialised. In that model
only the winner moves, by a common fixed fraction, so a prototype's averaging history is
indexed by its wins; both prototypes keep receiving points on the plateau. In \eqref{eq:ema},
the sums and counts decay at every batch, including batches with no assigned points. After a
gap, newly assigned points therefore carry greater relative weight. The mean-field link
between occupancy and effective sample size developed below concerns this per-batch forgetting.

\subsection{Landscapes, barriers and persistence}

The depth of a local minimum, the least rise on a path to a lower value, enters convergence
conditions for specific finite-state simulated-annealing chains \citep{hajek1988cooling}.
For distinct minimum values, this escape depth equals the length of the corresponding
zero-dimensional persistence interval. With ties, an escape-depth bound still bounds the
associated interval length. The minima and their merge levels define a merge tree, whose
associated zero-dimensional barcode records interval lifetimes
\citep{edelsbrunner2002topological,cohensteiner2007stability}.
For the $k$-means loss, disconnectivity graphs have been computed on small data sets, among them Fisher's Iris, by
locating minima and transition states: the landscapes are funnelled, and the barriers between
connected minima are small for most minima, although regions separated from the global minimum
by significant barriers remain \citep{dicks2022elucidating,dicks2023evolution}. Barcodes and merge
trees have been proposed as summaries of the loss functions of neural networks
\citep{barannikov2019barcodes,xie2024evaluating,geniesse2026visualizing}. For the population
$k$-means loss of separated spherical-Gaussian and uniform-ball mixtures, theory characterises
spurious minima through configurations such as two centroids on one component and one centroid
on two \citep{qian2022structures}. Discrete swap, split--merge and fission--fusion moves
\citep{kanungo2004local,franti2018efficiency,hong2025geometric} leave such configurations
directly; Section~\ref{sec:depth} builds explicit continuous paths from a related delete--insert
move to obtain upper bounds on barriers and, for strict local minima, on persistence at the
scale of the codebooks studied here.

\section{The averaging bias and its feedback}\label{sec:mechanism}

This section combines independent-sample identities with a stationary mean-field description of
the update and a Gaussian approximation to assignment probabilities. The simulations test the
resulting predictions; the identities alone do not establish the dynamics of adaptive clustering.

\paragraph{Effective sample size.} Without revival, a moving-average centroid is a weighted mean,
$c_j = \sum_i w_i x_i / \sum_i w_i$, where $i$ indexes the individual assignments received by
centroid $j$ across past batches (together with the starting centroid, weighted by its initial
pseudo-count) and each weight $w_i$ decays with the age of the batch in which assignment $i$
occurred. If these weights are fixed independently of the observations, and the observations are
independent draws from a fixed population with mean $\mu_j$ and covariance $\Sigma_j$, then
$\operatorname{Cov}(c_j) = \Sigma_j / m_j$ with
\begin{equation}\label{eq:kish}
m_j = \frac{\bigl(\sum_i w_i\bigr)^2}{\sum_i w_i^2} = \frac{N_j^2}{Q_j},
\qquad Q_j \leftarrow (1-\alpha_t)^2\, Q_j + \alpha_t^2\, n_j ,
\end{equation}
the effective sample size corresponding to the unequal-weighting variance factor in
\citet[Eq.~(4.3)]{kish1992weighting}. The recursion for $Q_j$ follows from the squared decay of
the per-row weights and requires one additional scalar per centroid, updated beside
\eqref{eq:ema}. Initialising the squared-weight sum with the squared initial count treats each
starting centroid as a single weighted observation. For adaptive assignments or repeated
observations, the weight ratio remains an operational summary, but the covariance interpretation
requires additional assumptions.

To describe the stationary scale, first replace each random batch count by its constant
population value. For a constant step and a fixed cluster share $p_j$, this deterministic-occupancy
approximation gives $N_j \to B p_j$ and
\begin{equation}\label{eq:window}
m_j \to W p_j, \qquad W = \frac{(2-\alpha)\,B}{\alpha}.
\end{equation}
With random batch counts, the statistics continue to fluctuate. This expression supplies a
mean-field scale rather than a deterministic limit of the realised effective sample size.
$W$ measures the total averaging window; the variance-equivalent sample size for a centroid is
its occupancy share of that window in this approximation. Evaluating this scale along the schedule
at the setting of Section~\ref{sec:emeans}, the window per centroid, $W/k$, is 18 rows at the
initial (peak) step $\alpha_0$ and grows about twelvefold.

\paragraph{The bias.} Under the independent-sample covariance model above, for a row $x$ that
is independent of $c_j$,
\begin{equation}\label{eq:bias}
\E\bigl[\lVert x - c_j\rVert^2 \,\big|\, x\bigr] = \lVert x - \mu_j\rVert^2 + \frac{\tr\Sigma_j}{m_j}.
\end{equation}
Consider two independent centroid estimates and an independent incoming row from one Gaussian
population (mean $\mu$, covariance $\Sigma$), with fixed effective sizes $m(1\pm\varepsilon)$.
For a small size imbalance, the better-averaged centroid is closer in expectation by
$2\varepsilon\,\tr\Sigma/m$ to leading order. Neglecting higher-order finite-sample terms, the
standard deviation of the difference of squared distances is $2\sqrt{2\,\tr\Sigma^2/m}$.
When contributions from covariance eigendirections are sufficiently dispersed to justify a
normal approximation, the leading-order probability of assignment to the better-averaged
centroid is
\begin{equation}\label{eq:prob}
\Phi\!\left(\varepsilon\sqrt{\frac{D}{2m}}\right),
\qquad D = \frac{(\tr\Sigma)^2}{\tr\Sigma^2},
\end{equation}
where $\Phi$ is the standard normal distribution function and $D$ is the participation ratio of
the spectrum of $\Sigma$ \citep{gao2017theory}, equal to the dimension for a round cluster.
Linearising this probability maps an imbalance $\varepsilon$ of effective sizes to shares
$\tfrac{1}{2}\bigl(1 \pm \varepsilon\sqrt{D/(\pi m)}\bigr)$, that is, a share imbalance of
$\varepsilon\sqrt{D/(\pi m)}$. Combining this with the stationary occupancy relation
\eqref{eq:window} gives a feedback model in which sizes follow shares. The even split is predicted
to be unstable when $m < D/\pi$. A separate isotropic-Gaussian displacement comparison motivates
the scale $m \approx \pi D/2$, equating the expected squared centroid fluctuation
$\tr\Sigma/m = d\sigma^2/m$ to the squared mean shift $(2/\pi)\sigma^2$ produced by a two-way
split. These are model scales, not general stability boundaries for arbitrary covariance spectra
or adaptive assignments. With full-data statistics, $m$ is the full cluster sample size in this
comparison. The behaviour of the actual algorithm and the low-dimensional regime are examined in
the controls below.

In simulation with two centroids on one Gaussian blob and constant step (varying the batch size),
no run starves for $d \le 8$, and the window per centroid ($W/2$) at which half of the runs starve
grows linearly with $d$: 0.8--0.95\,$d$ at step 0.35 and 1.7--1.9\,$d$ at step 0.1. A blob in
dimension 128 with participation ratio 10.6 shows starvation in 6\,\% of the runs at the smallest
window, and none otherwise. These simulations support $D$ as a relevant scale, with a
proportionality constant of order one that is not universal.

\paragraph{The cold start.} Neglecting the initial pseudo-count, after the first update of e-means
$m_j$ is approximately the number $n_j$ of rows received in the first batch, or one for a centroid
that received none and retains its starting row. With four rows per centroid per batch on average
and starting cells of very unequal size, many centroids are then single rows. Under the same
independent-sample model, \eqref{eq:bias} gives a single-row estimate an expected squared distance
$2\tr\Sigma$ from a new row of its population, and an estimate averaged from four rows a distance
$1.25\tr\Sigma$. These expectations approximate the competition between adaptively selected
centroids; they are not exact identities for their evolving cells.

\paragraph{The correction.} Assign each row to
\begin{equation}\label{eq:hk}
\arg\min_j \; \frac{m_j}{m_j+1}\,\lVert x - c_j\rVert^2 , \qquad m_j = \max\!\bigl(N_j^2/Q_j,\,1\bigr),
\end{equation}
where the floor at $1$ is a numerical safeguard against rounding or underflow.
Nonnegative weights imply $N_j^2/Q_j \ge 1$ in exact arithmetic whenever the ratio is defined.
For a fixed input $x$, the expected weighted cost under \eqref{eq:bias} is
$\lVert x - \mu_j\rVert^2 + (\tr\Sigma_j - \lVert x - \mu_j\rVert^2)/(m_j+1)$, which still
depends on $m_j$ (discounting small-$m_j$ centroids when $\lVert x - \mu_j\rVert^2 > \tr\Sigma_j$).
Averaging further over an independent new row from the same fixed population as centroid $j$ gives
$\tr\Sigma_j\,(1+1/m_j)\,m_j/(m_j+1) = \tr\Sigma_j$, whatever $m_j$: the sample-size effect
cancels in this average among centroids estimating the same population. The weight has the form of
Hartigan's join factor in \eqref{eq:hartigan}: multiplying the squared distance by it gives the
exact increase in the sum of squares when $x$ joins an ordinary cluster of $m_j$ points. Here
effective sample size replaces that count, so the rule need not monotonically decrease the
empirical loss. We call the rule \HK{} (Hartigan--Kish) and nearest-centroid assignment \NC{}.
Given the squared distances, it adds one multiplication per distance. Under the stationary
approximation, the decayed count $N_j \approx B p_j$ is smaller than $m_j$ by the factor
$(2-\alpha)/\alpha$, so using it produces a stronger multiplicative correction. This calibration
argument does not determine which weight achieves the lowest final loss. The additive correction
of \citet{chan2009scale}, $\lVert x - c_j\rVert^2 - \tr\widehat\Sigma_j/m_j$, is unbiased for any
$x$ under the independent-sample assumptions and with an unbiased covariance estimate. It needs a
running estimate of $\tr\Sigma_j$; we have not tested it.

These cancellations assume independent incoming observations and weights fixed independently
of their values. A row that is new to a centroid need not satisfy these conditions under adaptive
assignment. Late in a run, the averaging window spans several epochs and rows may already have
contributed to their current centroid. The sign and magnitude of the resulting distance bias
depend on their retained weights and assignment history; prior inclusion alone does not imply
a reversal of the bias.
\section{Experiments}\label{sec:experiments}

\subsection{Protocol}

\paragraph{Data.} DEEP1M as used by \citet{bessa2026emeans}: the first $10^6$ rows of Deep1B
\citep{babenko2016efficient}, 96 dimensions, with the e-means paper's 5{,}000 test rows (the
published fingerprints match). To assess differences of 0.1--0.3\,\% beyond those 5{,}000 rows,
we also evaluate on 100{,}000 further held-out rows of the same file (``auxiliary rows'').
Section~\ref{sec:sets} uses two further sets of the same size. SPACEV-1M is the first $10^6$
rows of Microsoft's SPACEV1B, document embeddings of a web search engine in 100 dimensions,
stored as 8-bit integers \citep{simhadri2022results}. It is one of the data sets of
\citet{bessa2026emeans}, and the published fingerprint of its training rows matches; our
held-out rows are 100{,}000 later rows of the same file, not those of that paper. SIFT1M is the
base set of $10^6$ SIFT descriptors in 128 dimensions of \citet{jegou2011product}, with its
100{,}000 learning vectors as held-out rows; it is not a data set of the e-means paper at this
size. Both are used unscaled, and loss comparisons are reported as relative differences.

For DEEP1M, the 10{,}000 rows immediately following the training prefix are permuted with seed
1234 and divided equally into validation and test sets; we use the latter. The auxiliary set
contains rows 1{,}010{,}000--1{,}109{,}999 of the same file, with zero-based indexing. Larger
training sets retain the original training prefix and append rows starting at index
1{,}110{,}000, excluding validation, test and auxiliary rows. SPACEV-1M uses the same held-out index range as
DEEP's auxiliary set. The embedding splits are disjoint by row index; SPACEV nevertheless
contains identical vector values across splits. No deduplication is applied to these embedding
sets.

\paragraph{Implementation.} We use the e-means GPU class in Faiss 1.16.0 in single precision,
with the e-means paper's settings, driven batch by batch so that assignment and statistics can
be replaced; update, schedule, shuffles, revival and closing are the library's. The class is
\texttt{QuantizedEmeans} with \texttt{quantizer=None}, giving unquantised assignment, and the
\texttt{throughput} batch law. For \HK{}, the squared-weight statistic starts at the squared
initial count and follows its stated recurrence; at a split, the donor's value is divided by
four and the child receives that same value. Our runs reproduce the ablation of the first
version of e-means:
with the library's default bfloat16 assignment, without revival the test error is 2.27\,\%
above that of the full algorithm (30 seeds; 2.30\,\% in single precision), against the
2.24\,\% published there. Section~\ref{sec:others} also
evaluates the full-precision class at the later library snapshot, through its own training routine.

\paragraph{Setting.} $k = 16{,}384$, $T = 3$ and the laws' recipe, unless stated. Paired variants of
a seed start from the same $k$ random rows; ten seeds, or five where stated. The reference is
Lloyd's algorithm at 25 iterations from the same starts, which agrees with Faiss's $k$-means
within 0.005\,\% in training error. This fixed iteration reference is not assumed to be a
converged local minimum. We report medians over seeds of per-seed relative differences, with
ranges spanning the observed seed minima and maxima. Ratios of medians are marked explicitly;
these summaries are descriptive, not confidence intervals or tests of equivalence.
A cluster is \emph{starved} if it holds fewer than 5\,\% of the mean
size (at most 3 rows here) in an exact assignment of the training set.

Training and held-out error are mean squared Euclidean distances per vector, averaged over
rows rather than coordinates. Every method, including \HK{}, is evaluated by ordinary,
unweighted nearest-centroid assignment. Our evaluation driver computes assignments in single
precision, then recomputes squared distances by direct subtraction and accumulates them in
double precision. Low occupancy alone does not identify a spurious cluster; on heterogeneous
data we also compare its prevalence with that under Lloyd's algorithm from the same starts.

\paragraph{Variants.} \emph{Full data}: every update uses the sums and counts of all rows,
scaled to one batch; schedule and number of updates are unchanged, removing mini-batch sampling noise.
\emph{No cold start}: one Lloyd iteration from the starting rows, counts set to their stationary
scale $B p_j$. \emph{Independent batches}: drawn with replacement.

\paragraph{Registration.} For experiments described as registered, the scripts record settings,
predictions and decision rules before the main reported runs. Separate code tests use seeds
outside the reported comparisons. Some criteria were amended after those tests but before the
main runs; the original criteria and their outcomes are retained. Here registration refers to
internally versioned protocols, not independent public preregistration. Failed predictions and
exploratory comparisons are identified below.

\paragraph{Machines.} A laptop GPU (4\,GB) for $n = 10^6$, on the three data sets; an NVIDIA
A100 for the replication and for larger $k$.

\subsection{Sampling, initialisation and the averaging window}\label{sec:starvation}

\begin{table}[t]
\centering\small
\caption{DEEP1M, $k = 16{,}384$, $T = 3$, ten seeds; medians over seeds. Starved clusters at the end, revivals per run,
and error relative to Lloyd's algorithm at 25 iterations from the same starts (training error
0.36208, test error 0.38947 on the paper's 5{,}000 rows). $^\dagger$Ratio of medians of two runs
with the same starts, not a per-seed statistic.}
\label{tab:main}
\setlength{\tabcolsep}{4.5pt}
\begin{tabular}{@{}lllrrrr@{}}
\toprule
assignment & statistics & revival & starved (\%) & revivals & train (\%) & test (\%)\\
\midrule
Lloyd, 25 iterations & full data & -- & 0.45 & -- & 0 & 0\\
\addlinespace
\NC{} (e-means) & mini-batches & yes & 0.00 & 6{,}877 & $-0.38$ & $-0.36$\\
\NC{} & mini-batches & no & 28.66 & 0 & $+2.61$ & $+1.83$\\
\NC{} & independent batches & no & 31.24 & 0 & $+4.48$ & $+3.11$\\
\NC{} & full data & no & 0.45 & 0 & $+0.43$ & $+0.19$\\
\NC{} & mini-batches, no cold start & no & 8.67 & 0 & $+0.25^\dagger$ & $+0.23^\dagger$\\
\addlinespace
\HK{} & mini-batches & yes & 0.00 & 14 & $-0.71$ & $-0.53$\\
\HK{} & mini-batches & no & 0.00 & 0 & $-0.71$ & $-0.51$\\
\bottomrule
\end{tabular}
\end{table}

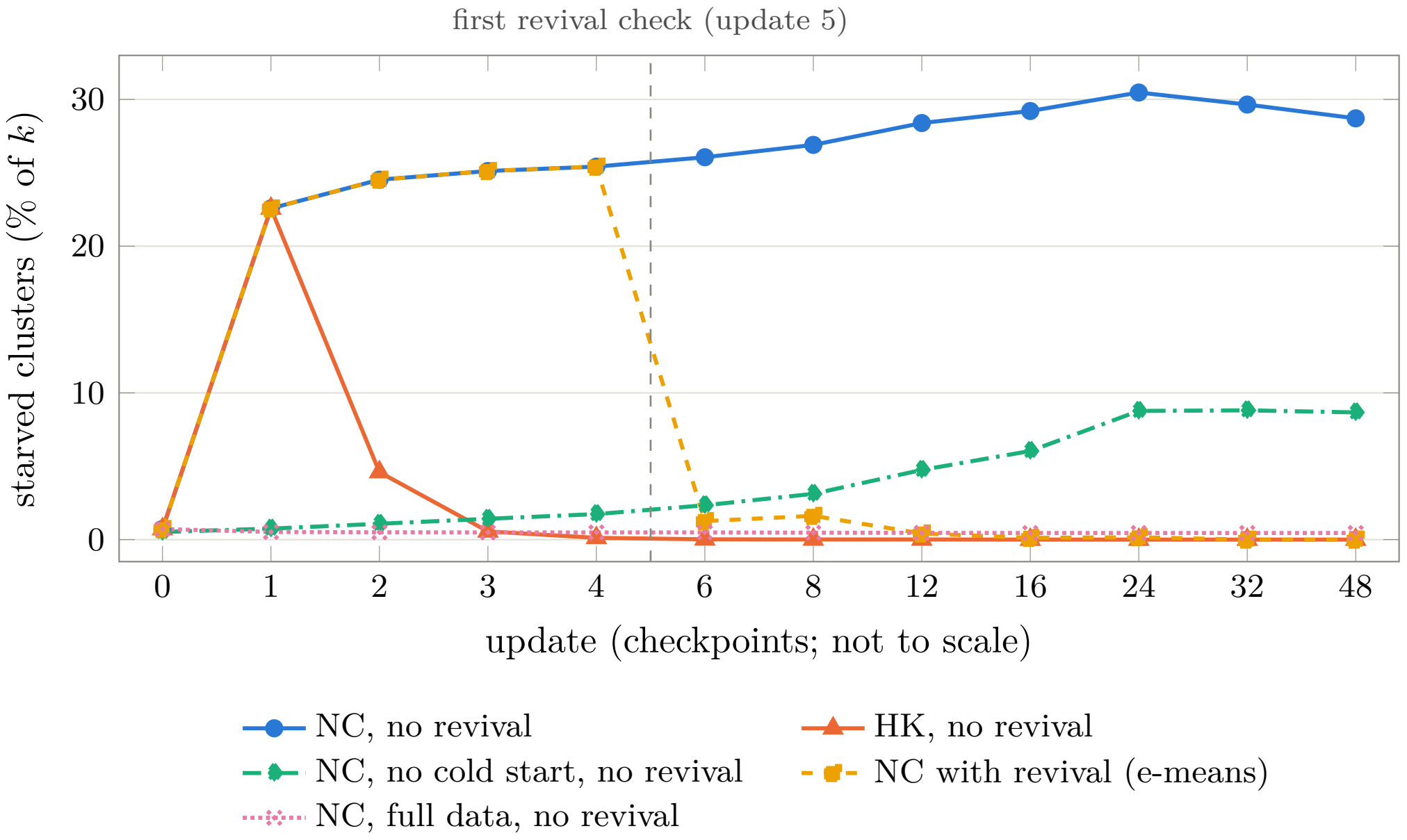
\begin{figure}[t]
\centering
\begin{tikzpicture}
\begin{axis}[
  width=0.86\linewidth, height=6.4cm,
  xlabel={update (checkpoints; not to scale)},
  ylabel={starved clusters (\% of $k$)},
  xmin=-0.4, xmax=11.4, ymin=-1.5, ymax=33,
  xtick={0,1,2,3,4,5,6,7,8,9,10,11},
  xticklabels={0,1,2,3,4,6,8,12,16,24,32,48},
  ymajorgrids, grid style={draw=gridc, line width=0.4pt},
  axis line style={draw=axisc}, tick style={draw=axisc},
  tick label style={font=\footnotesize}, label style={font=\small},
  clip=false,
  legend columns=2, legend cell align=left,
  legend style={draw=none, fill=none, font=\footnotesize, at={(0.5,-0.27)}, anchor=north,
                /tikz/every even column/.append style={column sep=1.2em}},
  every axis plot/.append style={line width=1.1pt, mark size=1.9pt},
]
\addplot[color=cA, mark=*] coordinates
 {(0,0.72) (1,22.57) (2,24.53) (3,25.12) (4,25.42) (5,26.06) (6,26.90) (7,28.39) (8,29.21) (9,30.47) (10,29.65) (11,28.71)};
\addlegendentry{\NC{}, no revival}
\addplot[color=cB, mark=triangle*, mark size=2.3pt] coordinates
 {(0,0.72) (1,22.57) (2,4.60) (3,0.56) (4,0.12) (5,0.02) (6,0.01) (7,0.01) (8,0.00) (9,0.00) (10,0.00) (11,0.00)};
\addlegendentry{\HK{}, no revival}
\addplot[color=cC, mark=diamond*, mark size=2.4pt, dash pattern=on 5pt off 2pt on 1pt off 2pt] coordinates
 {(0,0.52) (1,0.75) (2,1.08) (3,1.42) (4,1.74) (5,2.34) (6,3.12) (7,4.75) (8,6.04) (9,8.77) (10,8.81) (11,8.67)};
\addlegendentry{\NC{}, no cold start, no revival}
\addplot[color=cD, mark=square*, dashed] coordinates
 {(0,0.72) (1,22.57) (2,24.53) (3,25.12) (4,25.42) (5,1.26) (6,1.62) (7,0.42) (8,0.12) (9,0.16) (10,0.00) (11,0.00)};
\addlegendentry{\NC{} with revival (e-means)}
\addplot[color=cE, mark=x, mark size=2.6pt, densely dotted] coordinates
 {(0,0.72) (1,0.52) (2,0.50) (3,0.49) (4,0.49) (5,0.49) (6,0.47) (7,0.46) (8,0.45) (9,0.45) (10,0.45) (11,0.45)};
\addlegendentry{\NC{}, full data, no revival}
\draw[axisc, line width=0.5pt, dashed] (axis cs:4.5,-1.5) -- (axis cs:4.5,33);
\node[font=\scriptsize, text=black!70, anchor=south] at (axis cs:4.5,33.3) {first revival check (update 5)};
\end{axis}
\end{tikzpicture}
\caption{Starved clusters along a run (medians over ten seeds; DEEP1M, $k = 16{,}384$, $T = 3$,
48 updates). The first update leaves 22.6\,\% of clusters below the starvation threshold under
either assignment rule. Revival sharply reduces this fraction at its first check; the weighted
rule (\HK{}) lets most recover within three updates. Without the cold start, starvation builds
up gradually; with full-data statistics it remains near Lloyd's level. The final checkpoint
precedes closing, whereas the table reports occupancy after closing.}
\label{fig:timecourse}
\end{figure}

\paragraph{The full-data control.} Without revival the published update leaves 28.7\,\% of
the clusters starved (28.2 to 28.9 over the seeds). With the same starts, schedule and number of
updates but full-data statistics, 0.45\,\% are starved, as after 25 Lloyd iterations
(Table~\ref{tab:main}). Replacing mini-batch statistics with full-data statistics therefore
removes the large excess over Lloyd under this protocol. Independent batches produce slightly
more starvation than shuffled epochs.

\paragraph{Effect of the first mini-batch update.} After the first of 48 updates 22.6\,\% of the
clusters are starved (Figure~\ref{fig:timecourse}), and 71\,\% of the clusters starved at the
end were starved then. Endpoint starvation is strongly associated with the number $n_j$ of rows a centroid receives in the first
batch. Its mean is four, but 13.6\,\% of the centroids receive none and 16.8\,\% one, because the
cells of random starting rows differ widely in size. Of these, 83\,\% and 71\,\% end starved.
For $n_j = 2, 3, 4$ the fractions are 28\,\%, 8\,\% and 1.4\,\%, and from $n_j = 6$ on at most
0.1\,\%. The batch size chosen by the laws is close to the largest effect observed in this sweep: with 1,
2, 4, 8 and 16 rows per centroid per batch the first update starves 12.0, 23.5, 22.6, 12.6 and
5.2\,\% of the clusters.

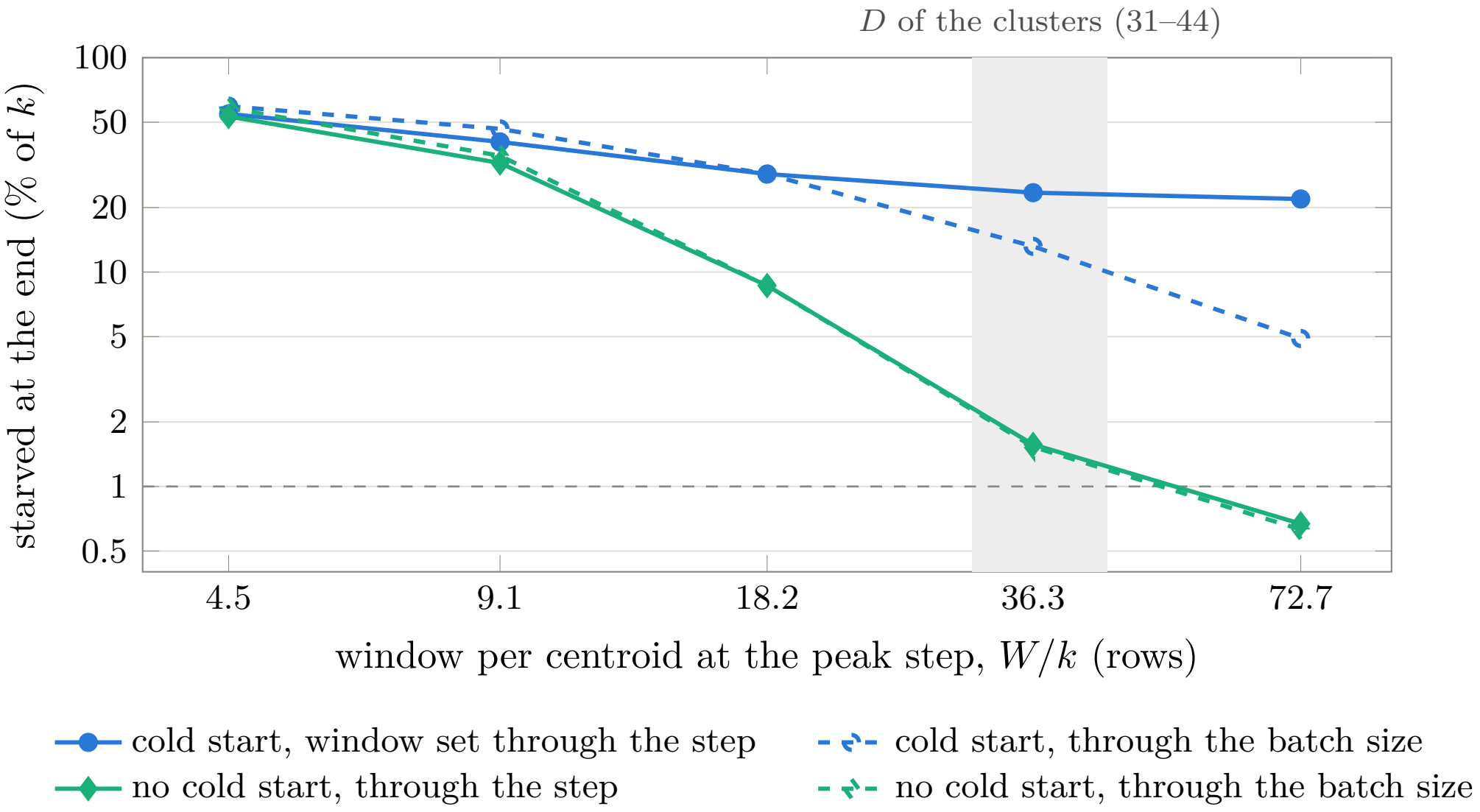
\begin{figure}[t]
\centering
\begin{tikzpicture}
\begin{axis}[
  width=0.80\linewidth, height=6.2cm,
  xmode=log, ymode=log, log basis x=2,
  xlabel={window per centroid at the peak step, $W/k$ (rows)},
  ylabel={starved at the end (\% of $k$)},
  xmin=3.6, xmax=92, ymin=0.4, ymax=100,
  xtick={4.5,9.1,18.2,36.3,72.7}, xticklabels={4.5,9.1,18.2,36.3,72.7},
  ytick={0.5,1,2,5,10,20,50,100}, yticklabels={0.5,1,2,5,10,20,50,100},
  ymajorgrids, grid style={draw=gridc, line width=0.4pt},
  axis line style={draw=axisc}, tick style={draw=axisc},
  tick label style={font=\footnotesize}, label style={font=\small},
  clip=false,
  legend columns=2, legend cell align=left,
  legend style={draw=none, fill=none, font=\footnotesize, at={(0.5,-0.27)}, anchor=north,
                /tikz/every even column/.append style={column sep=1.2em}},
  every axis plot/.append style={line width=1.1pt, mark size=1.9pt},
]
\fill[black!7] (axis cs:31,0.4) rectangle (axis cs:44,100);
\node[font=\scriptsize, text=black!70, anchor=south] at (axis cs:37,104) {$D$ of the clusters (31--44)};
\draw[axisc, line width=0.5pt, dashed] (axis cs:3.6,1) -- (axis cs:92,1);
\addplot[color=cA, mark=*] coordinates {(4.5,54.67) (9.1,40.48) (18.2,28.66) (36.3,23.46) (72.7,21.92)};
\addlegendentry{cold start, window set through the step}
\addplot[color=cA, mark=o, dashed] coordinates {(4.5,59.39) (9.1,46.55) (18.2,28.66) (36.3,13.18) (72.7,4.90)};
\addlegendentry{cold start, through the batch size}
\addplot[color=cC, mark=diamond*, mark size=2.4pt] coordinates {(4.5,53.18) (9.1,32.27) (18.2,8.65) (36.3,1.57) (72.7,0.67)};
\addlegendentry{no cold start, through the step}
\addplot[color=cC, mark=diamond, mark size=2.4pt, dashed] coordinates {(4.5,58.24) (9.1,34.88) (18.2,8.65) (36.3,1.53) (72.7,0.63)};
\addlegendentry{no cold start, through the batch size}
\end{axis}
\end{tikzpicture}
\caption{Starved clusters at the end against the window per centroid, nearest-centroid
assignment without revival (medians over ten seeds with the cold start and over five without
it; the recipe is at 18.2). Without the cold start the two ways of changing the window agree, and starvation
falls below 1\,\% (dashed line) at an interpolated 55--56 rows. Interpolation is linear in
starved fraction against log window. The shaded band spans dimension estimates obtained with
different estimators and cluster subsets; it is not an uncertainty interval.}
\label{fig:window}
\end{figure}

\paragraph{Post-initialisation drift and window dependence.} Started without the cold start, the update still leaves
8.7\,\% of the clusters starved, and they accumulate over the first epoch and a half
(Figure~\ref{fig:timecourse}). This residue responds to the window in qualitative agreement with
Section~\ref{sec:mechanism} (Figure~\ref{fig:window}): it falls below 1\,\% at an interpolated
peak-step window of 55
to 56 rows per centroid, whether the window is enlarged through the step or through the batch.
Estimates of the participation ratio of the within-cluster covariance of DEEP1M span 31 to 44,
using different estimators and minimum cluster sizes, so the corresponding window is about 1.3
to 1.8\,$D$. The plug-in estimate uses a small subset of large clusters; the U-statistic covers
a broader subset. This span is not a confidence interval for a common cluster population, and
the window-to-dimension comparison does not establish a universal threshold. With the cold start
the same sweep never goes below 4.9\,\%: the initial loss of occupancy can obscure the window
dependence. The recipe's own window at the peak step is 18 rows per centroid.

\subsection{Noise and revival in the nearest-centroid controls}\label{sec:twobytwo}

\begin{table}[t]
\centering\small
\caption{DEEP1M, $k = 16{,}384$, five seeds; medians over seeds. Error relative to Lloyd's algorithm at 25 iterations
(\%; training / paper's test rows) and revivals per run, for three and five epochs.}
\label{tab:2x2}
\begin{tabular}{@{}llrrrr@{}}
\toprule
 & & \multicolumn{2}{c}{$T = 3$} & \multicolumn{2}{c}{$T = 5$}\\
\cmidrule(lr){3-4}\cmidrule(l){5-6}
statistics & revival & train / test & revivals & train / test & revivals\\
\midrule
mini-batches (e-means) & yes & $-0.39$ / $-0.42$ & 6{,}875 & $-1.03$ / $-0.74$ & 7{,}492\\
mini-batches & no & $+2.62$ / $+1.78$ & 0 & $+2.13$ / $+1.58$ & 0\\
full data & yes & $+0.38$ / $+0.13$ & 188 & $+0.14$ / $+0.03$ & 188\\
full data & no & $+0.43$ / $+0.19$ & 0 & $+0.20$ / $+0.11$ & 0\\
\addlinespace
independent batches & yes & $+1.75$ / $+1.02$ & 7{,}436 & $+1.06$ / $+0.48$ & 8{,}417\\
mini-batches, no cold start & yes & $-0.47$ / $-0.45$ & 2{,}466 & $-1.07$ / $-0.65$ & 3{,}148\\
mini-batches, \HK{} & yes & $-0.72$ / $-0.61$ & 13 & $-1.28$ / $-0.65$ & 11\\
\bottomrule
\end{tabular}
\end{table}

Table~\ref{tab:2x2} crosses sampling noise with revival. Within the nearest-centroid factorial
comparison, only shuffled mini-batches combined with revival end below Lloyd's algorithm.
With full-data statistics revival fires 188 times and the run stays above
Lloyd, and 0.77\,\% ($T=3$) and 1.19\,\% ($T=5$) above e-means in training error. Revival
modestly improves the full-data loss but does not close the gap to Lloyd at either budget;
mini-batch sampling without revival also ends above Lloyd in these configurations.

The gain persists without the cold start: started without it,
e-means at three epochs gains at least as much with a third of the revivals. Independent batches with revival
end above Lloyd, against our prediction, although 20 further Lloyd iterations bring them below
Lloyd at 45 iterations. The sampling protocol therefore affects the final loss in these tests.

Why the pair gains is not established here. One reading is that revival under noise is a
stream of split--merge moves. Deletion can be cheap if the few rows served by a removed centroid
have nearby alternatives; a small count alone does not guarantee this. Counting, by the
procedure of \citet{aryan2026pisces}, the split--merge moves that
would still lower the error of a final codebook gives 468 for Lloyd, 268 for e-means and 100
for \HK{} at $T=3$ (ten seeds); their report gives 282 for e-means and 45 for PISCES. This is
consistent with the reading and does not prove it. Section~\ref{sec:depth} examines how far
related moves lead from each codebook after refinement, and at what certified cost.

\subsection{Weighted assignment without revival}\label{sec:hk}

Replacing nearest-centroid assignment by \eqref{eq:hk} with the same update and training protocol gives the last
two rows of Table~\ref{tab:main}. The first update is the same under both rules, since all
starting centroids are single rows with equal weights, and leaves 22.6\,\% of the clusters
starved. Under \HK{} 4.6, 0.56, 0.12 and 0.02\,\% remain after updates 2, 3, 4 and 6
(Figure~\ref{fig:timecourse}), and none at the end, without any revival. With revival enabled it
fires 14 times per run instead of 6{,}877. Switching it off changes the training error of \HK{}
by $+0.001\,\%$ ($-0.010$ to $+0.011$), against $+3.0\,\%$ for \NC{}.

\HK{} ends below the mass-based e-means baseline in every seed: by 0.33\,\% in training error (0.31 to 0.37), by
0.14\,\% on the paper's test rows (0.03 to 0.36), and, in a second run of the same seeds without
revival, by 0.12\,\% on the auxiliary rows (0.05 to 0.17). Against Lloyd at 25 iterations it gains
0.71\,\% in training error where e-means gains 0.38\,\%. At five epochs \HK{} with revival is
0.25\,\% below e-means in training error and 0.12\,\% on the test rows (Table~\ref{tab:2x2}).

\paragraph{Replication and scale.} On an A100, from the laptop's starts (five seeds), \NC{}
without revival starves 28.68\,\% of the clusters and \HK{} none, and every median training
error is within 0.013\,\% of the laptop's. The paper's 5{,}000 test rows are less stable: for
\HK{} without revival their error differs by 0.11\,\% between the machines, above the 0.1\,\%
we had set as tolerance, while the error on the auxiliary rows differs by 0.003\,\%.

Table~\ref{tab:scale} then increases $k$ and $n$ in approximately fourfold steps, twice, at about 61 rows per
cluster and with the laws' recipe. The starved fraction without revival rises slowly, from
28.7 to 30.9\,\%. Under \HK{} at most three clusters of 262{,}144 starve. The gain of e-means
over Lloyd's algorithm stays at 0.39\,\%, and \HK{} without revival stays below e-means, by
0.33 to 0.40\,\% in training error and 0.11 to 0.13\,\% on the auxiliary rows. The four
predictions registered for each step held. The cold start behaves as at the smaller size: at
$k = 262{,}144$, 89\,\% of the clusters revived at the first check had received at most one
row in the first batch.

\begin{table}[t]
\centering\small
\caption{Scale. Deep1B rows, approximately 61 per cluster, $T = 3$, the laws' recipe, on an A100; five seeds,
three at the largest size. Starved clusters at the end without revival (\% of $k$); e-means
against Lloyd's algorithm at 25 iterations in training error; \HK{} without revival against
e-means in training error and on the auxiliary rows. Medians of per-seed differences in \%,
with ranges.}
\label{tab:scale}
\setlength{\tabcolsep}{4.5pt}
\begin{tabular}{@{}rrrrrrr@{}}
\toprule
 & & \multicolumn{2}{c}{starved} & e-means & \multicolumn{2}{c}{\HK{} vs e-means}\\
\cmidrule(lr){3-4}\cmidrule(l){6-7}
$k$ & $n$ & \NC{} & \HK{} & vs Lloyd & train & aux.\\
\midrule
16{,}384 & 1{,}000{,}000 & 28.68 & 0.000 & $-0.387$ & $-0.329$ ($-0.335$, $-0.321$) & $-0.133$ ($-0.178$, $-0.027$)\\
65{,}536 & 3{,}997{,}696 & 30.09 & 0.000 & $-0.393$ & $-0.360$ ($-0.375$, $-0.354$) & $-0.107$ ($-0.180$, $-0.092$)\\
262{,}144 & 15{,}990{,}784 & 30.95 & 0.001 & $-0.389$ & $-0.404$ ($-0.404$, $-0.402$) & $-0.123$ ($-0.175$, $-0.081$)\\
\bottomrule
\end{tabular}
\end{table}

\subsection{Two further embedding sets}\label{sec:sets}

We repeated the comparison on SPACEV-1M and SIFT1M with the setting of Table~\ref{tab:main} and
five seeds (Table~\ref{tab:sets}). The predictions were written before the effective dimension
of the new sets was measured, in three cases. If $D \ge 30$ by both estimators used for DEEP1M:
at least 15\,\% of the clusters starve under \NC{} without revival and at most 0.5\,\% under
\HK{}; \HK{} without revival ends at or below e-means in training error; and with \HK{} revival
fires less than one hundredth as often. If $D \le 10$ by both: \NC{} without revival starves at
most 3\,\% of $k$ more than Lloyd's algorithm. Otherwise no level is predicted, and \HK{}
starves at most a fifth of what \NC{} does. A further prediction ordered the sets: the window
per centroid is the same on all three, so the excess of starved clusters over Lloyd's algorithm
should grow with $D$.

\begin{table}[t]
\centering\small
\caption{Three embedding sets at $n = 10^6$, $k = 16{,}384$, $T = 3$, five seeds, in the order of
the participation ratio $D$ of Lloyd's clusters (plug-in estimate on clusters of at least 200
rows; U-statistic on clusters of at least 20). Starved clusters at the end (\% of $k$) for
Lloyd's algorithm at 25 iterations and for \NC{} and \HK{} without revival; revivals per run
when revival is enabled; e-means against Lloyd's algorithm in training error, and \HK{} without
revival against e-means in training error and on 100{,}000 held-out rows (medians of per-seed
differences, \%). The row of DEEP1M is that of Table~\ref{tab:scale}, run on the A100; the other
two sets ran on the laptop GPU. Dimension estimates use one Lloyd solution per data set and
distinct cluster-size subsets; their displayed spans are not confidence intervals.}
\label{tab:sets}
\setlength{\tabcolsep}{4pt}
\begin{tabular}{@{}lrcrrrrrrrr@{}}
\toprule
 & & & \multicolumn{3}{c}{starved} & \multicolumn{2}{c}{revivals} & e-means & \multicolumn{2}{c}{\HK{} vs e-means}\\
\cmidrule(lr){4-6}\cmidrule(lr){7-8}\cmidrule(l){10-11}
data set & $d$ & $D$ & Lloyd & \NC{} & \HK{} & \NC{} & \HK{} & vs Lloyd & train & held-out\\
\midrule
SIFT1M & 128 & 23--31 & 0.28 & 13.65 & 0.00 & 5{,}334 & 24 & $-0.322$ & $-0.324$ & $-0.155$\\
DEEP1M & 96 & 31--44 & 0.44 & 28.68 & 0.00 & 6{,}899 & 14 & $-0.387$ & $-0.329$ & $-0.133$\\
SPACEV-1M & 100 & 51--64 & 0.38 & 36.46 & 0.00 & 9{,}966 & 26 & $-0.307$ & $-0.396$ & $-0.178$\\
\bottomrule
\end{tabular}
\end{table}

The two participation-ratio estimates span 51 to 64 on SPACEV-1M and 23 to 31 on SIFT1M,
against 31 to 44 on DEEP1M. The first case therefore applied to SPACEV-1M and the third to
SIFT1M, and both held. Without revival 36.5\,\% of the clusters starve on SPACEV-1M (35.9 to
36.6 over the seeds) and 13.6\,\% on SIFT1M (13.6 to 14.1), where Lloyd's algorithm leaves 0.38
and 0.28\,\%. With DEEP1M between them, the three sets are ordered as $D$, as predicted. SIFT1M,
whose estimates of $D$ straddle 30, stays just below the 15\,\% threshold of the first case,
although that case was not its specified test. The ordering is an association across different
data sets, not an isolated test of dimension or a universal scaling law.

Under \HK{} no cluster starves on either set in any seed. Revival, when enabled, fires 26 and
24 times per run against 9{,}966 and 5{,}334. \HK{} without revival ends below e-means in every
seed: by 0.40\,\% (0.37 to 0.41) and 0.32\,\% (0.30 to 0.34) in training error, and by 0.18\,\%
(0.10 to 0.19) and 0.16\,\% (0.06 to 0.20) on the held-out rows.

The new sets show a time course resembling Figure~\ref{fig:timecourse}. The first update starves 25.4\,\% of the
clusters on SPACEV-1M and 12.2\,\% on SIFT1M under either rule, and under \HK{} 0.06 and
0.12\,\% remain after the fourth update. Under \NC{} the sets differ after the cold start.
Between updates 4 and 24 the starved fraction rises from 29.7 to 38.8\,\% on SPACEV-1M and from
25.4 to 30.5\,\% on DEEP1M, and stays between 15.4 and 15.7\,\% on SIFT1M. The accumulation
that Section~\ref{sec:starvation} relates to the window is thus stronger where $D$ is larger,
with little net accumulation on the set with the smallest $D$. This is consistent with the
proposed mechanism. We have not run the window sweep on these sets, so
their critical windows are not measured.

\subsection{Decomposing the weighted assignment rule}\label{sec:decompose}

\begin{table}[t]
\centering\small
\caption{DEEP1M, $k = 16{,}384$, $T = 3$; ten seeds, or five ($\ddagger$). Variants of the weighted rule
and Hartigan's exact algorithm. Starved clusters after update 4 and at the end; error relative to
Lloyd at 25 iterations on the training set and on the 100{,}000 auxiliary rows.}
\label{tab:decompose}
\begin{tabular}{@{}lllrrrr@{}}
\toprule
 & & & \multicolumn{2}{c}{starved (\%)} & \multicolumn{2}{c}{error vs Lloyd (\%)}\\
\cmidrule(lr){4-5}\cmidrule(l){6-7}
size $m_j$ in the weight & active & revival & upd.\ 4 & end & train & aux.\\
\midrule
none (\NC{}, e-means) & -- & yes & 25.42 & 0.01 & $-0.39$ & $-0.37$\\
effective size (\HK{}) & all updates & no & 0.12 & 0.00 & $-0.71$ & $-0.49$\\
decayed count $N_j$\,$^\ddagger$ & all updates & no & 9.42 & 0.00 & $-0.36$ & $-0.68$\\
population $N_j n/B$ & from epoch 2 & no & 25.42 & 0.64 & $+0.85$ & $-0.01$\\
population $N_j n/B$ & from epoch 2 & yes & 25.42 & 0.00 & $-0.62$ & $-0.57$\\
\addlinespace
effective size\,$^\ddagger$ & updates 1--5 & no & 0.10 & 4.01 & $-0.14$ & $+0.04$\\
effective size\,$^\ddagger$ & updates 1--16 & no & 0.10 & 0.11 & $-0.62$ & $-0.36$\\
\addlinespace
Hartigan, exact, 3 passes & -- & -- & -- & 0.00 & $-0.17$ & $-0.15$\\
Hartigan, exact, 25 passes & -- & -- & -- & 0.00 & $-1.67$ & $-0.64$\\
\bottomrule
\end{tabular}
\end{table}

\paragraph{The size.} Effective-size and decayed-count weighting both eliminate endpoint
starvation in these runs (Table~\ref{tab:decompose}); the population-based variant retains some
starved clusters without revival. The variants differ in occupancy recovery and final loss.
After update 4, 0.12\,\% of the clusters are starved under the
effective size and 9.4\,\% under the decayed count. The population-based rule, which as in
h-means starts with the second epoch, leaves the first epoch to nearest-centroid assignment and
ends above Lloyd in training error unless revival is kept. This arm changes activation timing
as well as the size estimate, so it is not a size-only ablation. The effective size gives the lowest
training error of the three. It does not give the lowest held-out error: the decayed count, which
applies a stronger correction under the stationary model and yields the most balanced partition,
ends 0.20\,\% below it on the auxiliary rows, and below it in each of five seeds. The derivation motivates
effective sample size; these data do not single it out empirically.

\paragraph{When it acts.} With the weights applied during the first five updates only, the cold
start is repaired but 4.0\,\% of the clusters starve again under nearest-centroid assignment, and
the run ends above e-means. Applied through the first epoch, the weights keep 70\,\% of the
gain over e-means. Starvation is thus not only an event of the cold start, in agreement with
Section~\ref{sec:starvation}.

\paragraph{Weighted assignment versus exact Hartigan updates.} Hartigan's exact algorithm imposes stronger relocation
conditions than Lloyd's algorithm. Run on the full data in blocked form, it gains 1.67\,\% over Lloyd
with 25 passes, more than any mini-batch variant, and 0.17\,\% with 3 passes, a quarter of what
\HK{} gains with 3. These comparisons use data passes, not matched computational costs.
The gains differ under this protocol, but the comparison does not isolate how much of the
advantage of \HK{} is specifically due to removing the averaging bias.

\subsection{Other methods at the same setting}\label{sec:others}

\begin{table}[t]
\centering\small
\caption{DEEP1M, $k = 16{,}384$, three passes (25 iterations for Faiss $k$-means), from the same
starts except h-means, which uses its own warm start. Error relative to Faiss $k$-means (\%).
Public implementations on CPU, seeds 1--5, ratios of medians; cost-based revival with the
library's main branch (commit 6074b69e) on GPU, seeds 1--5, ratios of medians; \HK{} on GPU, ten
seeds, medians of per-seed differences against Lloyd.}
\label{tab:others}
\begin{tabular}{@{}lrrrr@{}}
\toprule
method & revivals & train & test (5{,}000) & aux.\ (100{,}000)\\
\midrule
e-means, release 1.16.0 \citep{bessa2026emeans} & 6{,}867 & $-0.39$ & $-0.49$ & $-0.39$\\
PISCES \citep{aryan2026pisces} & 14{,}444 & $-0.70$ & $-0.72$ & $-0.67$\\
h-means \citep{monteiro2026hmeans} & 1{,}783 & $-0.86$ & $-0.43$ & $-0.44$\\
e-means, cost-based revival \citep{cabannes2026costrevival} & 8{,}558 & $-0.86$ & $-0.71$ & $-0.68$\\
\HK{}, no revival (this work) & 0 & $-0.71$ & $-0.51$ & $-0.49$\\
\bottomrule
\end{tabular}
\end{table}

Table~\ref{tab:others} places \HK{} among the public implementations. PISCES reproduces on our
machine the gain it reports over e-means ($-0.28\,\%$ on the test rows, five of five seeds).
Paired with \HK{} by start, it differs in training error by $+0.01\,\%$ and is lower on the test
rows by 0.19\,\% (five registered seeds; 0.23\,\% over ten, in every seed). h-means has the lowest
rounded training error jointly with cost-based revival below. Its auxiliary-row error is lower
than e-means', but its error on the e-means paper's test rows is higher.

\paragraph{Cost-based revival.} We evaluate the snapshot identified in the table, which was on
the main branch of Faiss and absent from the installed release when checked
(Section~\ref{sec:followups}). The CPU class of that snapshot calls native functions that release
1.16.0 does not have, so we ran its full-precision GPU class against the installed release,
through the library's own training routine, from the starts of seeds 1 to 5. The control was
fixed before the run: the same code with revival switched off. It reproduces the release's
class on the same path within a relative difference of at most $1.1\times10^{-16}$ in
training error, agrees with our runs of \NC{} without revival within 0.053\,\% in training
error, and starves 28.9\,\% of the clusters (4{,}609 to 4{,}764 of 16{,}384). Substantial endpoint
starvation therefore persists in the no-revival control of this later implementation.

The following comparisons use medians of per-seed relative differences, whereas the table
reports ratios of medians against Faiss. With its default the newer code moves 8{,}558 centroids
per run, against 6{,}930 for the mass-based rule on the same path, leaves no cluster starved at
the end, and ends 0.86\,\% below Lloyd's
algorithm in training error (0.82 to 0.87) and 0.67\,\% on the auxiliary rows (0.66 to 0.76).
Paired with \HK{} without revival by start, it is lower in every seed and on every measure: by
0.15\,\% in training error (0.12 to 0.16), by 0.23\,\% on the test rows (0.04 to 0.37) and by
0.20\,\% on the auxiliary rows (0.14 to 0.26). Against PISCES it is 0.15\,\% lower in training
error and differs on held-out rows by $+0.01\,\%$ on the test rows and $-0.02\,\%$ on the auxiliary
rows. The updated mass-based implementation also improves training error, consistent with a
contribution from the revised split: mass-based revival with it
ends 0.09\,\% lower in training error than with the old one, in every seed.

The registered numerical bounds for this run were met: starvation without revival as in the release;
more than 3{,}000 revivals and fewer than 0.5\,\% of the clusters starved; errors against
Lloyd's algorithm between $-0.9$ and $-0.4\,\%$ in training and between $-0.8$ and $-0.4\,\%$
on the auxiliary rows; a difference from \HK{} within 0.2\,\% in training error, and of 0 to
0.3\,\% in favour of cost-based revival on the auxiliary rows. We had placed its training error
between those of e-means and PISCES; it is at the lower end of the band, below PISCES. That
anticipated ordering therefore failed, even though the numerical bounds were met.

One exploratory comparison was not registered and is computed from the stored runs. Paired by
start, the decayed-count variant of Table~\ref{tab:decompose}, which has no revival either,
differs from cost-based revival on the auxiliary rows by $-0.005\,\%$ ($-0.01$ to $+0.03$ over the five seeds)
and is 0.50\,\% above it in training error. On the 5{,}000 test rows the difference, 0.11\,\% in
favour of cost-based revival, changes sign across the seeds.

\paragraph{Cost-based revival on the further sets.} We ran the same comparison on SPACEV-1M
and SIFT1M: the same commit, five seeds, the starts of Section~\ref{sec:sets}, the laptop GPU.
The control held on both sets: with revival switched off the newer code reproduces the release
exactly and agrees with our runs of \NC{} without revival within 0.021\,\% in training error.
Cost-based revival moves 11{,}461 and 6{,}794 centroids per run and leaves at most three
clusters starved. Paired with \HK{} without revival by start, on SPACEV-1M it is lower by
0.355\,\% in training error (0.324 to 0.362) and by 0.490\,\% on the held-out rows (0.444 to
0.528). On SIFT1M it is lower by 0.035\,\% in training error (0.016 to 0.066) and higher by
0.085\,\% on the held-out rows (0.004 to 0.135): there \HK{} is lower on the held-out rows in
every seed. The registered band for these differences, 0 to 0.3\,\% in favour of cost-based
revival, failed on both sets, in opposite directions. With DEEP1M between them (0.20\,\% on its
auxiliary rows), the held-out advantage of cost-based revival over \HK{} is ordered as $D$
across the three sets. This ordering was not predicted, and three sets do not establish it.

\paragraph{The net-gain condition of 25 November.} We repeated the runs of cost-based revival with the rule
of commit b14b3d69 (Section~\ref{sec:followups}) on the same starts, on DEEP1M, SPACEV-1M and
SIFT1M. In every seed the number of moves is the same and the training and held-out errors
differ by less than 0.0001\,\% from those of the earlier rule, so the comparisons of this
section hold for both.

\HK{} as derived is thus not the best of these methods: cost-based revival is lower in both
errors on DEEP1M and SPACEV-1M, and PISCES on held-out rows on DEEP1M. On SIFT1M the median
relative differences between the two are within 0.1\,\%, with \HK{} lower on the held-out rows. What distinguishes \HK{} is
that it comes within about half of one percent of them (medians) at these settings with no
revival step, no revival threshold and no split rule. We have not combined the weighted rule
with cost-based revival; Section~\ref{sec:lowd} reports cost-based revival on the tabular data.

\subsection{Low effective dimension}\label{sec:lowd}

\paragraph{Synthetic mixtures of known $D$.} 256 well-separated Gaussian components in dimension
96 with participation ratio $D$ between 2 and 64, two centroids per component, no cold start,
no revival, three seeds; the window per centroid $w$ is set through the step. No centroid ends
starved for $D \le 8$ at any tested window, down to one row; at $D = 16$ at most 0.4\,\% of the centroids do.
At $D = 32$ and $64$ starvation is substantial below a critical window and absent above it
(Table~\ref{tab:synthetic}): the 1\,\% crossing is at 17.7 rows ($0.55\,D$) and 57.3 rows
($0.90\,D$). We had predicted a crossing between $D$ and $2D$; the observed crossings fall below
that band. The coefficients differ: 0.55 to 0.90 here and 1.3 to 1.8 on DEEP1M. These controls
support a qualitative dependence on dimension and window size, without establishing a
universal coefficient or validating the assignment-probability approximation on real embeddings.

\begin{table}[t]
\centering\small
\caption{Synthetic Gaussian mixtures with two centroids per component, no cold start and no
revival: starved centroids at the end (\% of $k$, medians over three seeds)
against the window per centroid $w$, for components of participation ratio $D$.}
\label{tab:synthetic}
\begin{tabular}{@{}rrrrrrrrrr@{}}
\toprule
$D$ $\backslash$ $w$ & 1 & 2 & 4 & 8 & 16 & 32 & 64 & 128 & 256\\
\midrule
2, 4, 8 & 0 & 0 & 0 & 0 & 0 & 0 & 0 & 0 & 0\\
16 & 0.20 & 0.20 & 0 & 0 & 0 & 0 & 0 & 0 & 0\\
32 & 7.23 & 10.16 & 11.13 & 10.74 & 1.17 & 0 & 0 & 0 & 0\\
64 & 50.0 & 50.0 & 50.0 & 50.0 & 50.0 & 6.25 & 0 & 0 & 0\\
\bottomrule
\end{tabular}
\end{table}

\paragraph{Tabular data.} Covertype, KDD Cup~99 (the 10\,\% file) and Shuttle
\citep{kelly2023uci}, with preprocessing adapted from \citet{weiss2026small}, the same values of
$k$, two epochs and five seeds. Our KDD input differs from the full file used in that work.
Labels and exact duplicate feature rows are removed, KDD's categorical features are one-hot
encoded, and constant features are discarded. Feature means and standard deviations are
computed over all deduplicated rows before splitting, including held-out features. Thus,
codebooks are fitted only to training rows, but preprocessing also uses held-out features.
A permutation with seed 1234 reserves 20{,}000 rows, whose second half forms the test set;
Shuttle's original files are pooled before this split.
The participation ratio of their clusters is 3.5 to 5.0 (clusters of at least
200 rows, $k = 256$). Nearest-centroid
assignment without revival leaves a median excess of at most 1.6\,\% of $k$ over Lloyd's
algorithm from the same starts. Mass-based revival nevertheless increases median test error
in all eight configurations (Table~\ref{tab:lowd}); sensitivity to small isolated groups is
also reported by \citet{weiss2026small} and \citet{sahai2026rare}. An exploratory analysis of
error concentration gives further context. On Covertype
at $k = 1{,}024$ and $4{,}096$ the damage is carried by about ten test rows that lose their
centroid and account for 92 to 96\,\% of the test error with revival; at $k = 256$ Lloyd's
algorithm also has large errors on these rows, accounting for the $-85\,\%$ of the runs without revival. On Shuttle ten
rows dominate the test error of every method, and on KDD Cup~99 the damage is spread over the
data. Across these configurations, the median test error of the weighted rule without revival
is never above Lloyd by more than 0.06\,\%. On KDD
Cup~99 it is also 7 to 29\,\% below nearest-centroid assignment without revival, which the bias
does not explain, despite little excess starvation relative to Lloyd. Other effects of weighted
assignment may contribute; these experiments do not identify the cause of that gain.

The original prediction of little absolute starvation (N2) failed, and its failure threshold
was crossed. After the separate code test but before the main runs, a criterion based on excess
starvation relative to Lloyd (N2') was added; it was met. This supplements the original test
without replacing its outcome. Other predictions also failed: revival was expected to have
little effect in two Covertype configurations (N4), and \HK{} without revival was expected
never to leave more starved clusters than nearest-centroid assignment without revival (N5).
The predicted small difference in test error between these rules (N6) also failed. The analysis
of error concentration was performed after the run and is exploratory.

\begin{table}[t]
\centering\small
\caption{Tabular data, $T = 2$, five seeds. Participation ratio $D$ of Lloyd's clusters with at
least 200 rows ($^\ast$with at least 20); starved clusters of \NC{} without revival in excess of
Lloyd's (\% of $k$); test error relative to Lloyd at 25 iterations (\%, medians of per-seed
differences). Test errors use the held-out split of the deduplicated, globally standardised data.}
\label{tab:lowd}
\begin{tabular}{@{}lrrrrrr@{}}
\toprule
 & & & & \multicolumn{3}{c}{test error vs Lloyd (\%)}\\
\cmidrule(l){5-7}
data set & $k$ & $D$ & excess starved & e-means & \NC{}, no revival & \HK{}, no revival\\
\midrule
Covertype & 256 & 5.0 & $+1.56$ & $+15$ & $-85$ & $-85$\\
Covertype & 1{,}024 & 4.8 & $+0.29$ & $+1{,}114$ & $-0.1$ & $+0.05$\\
Covertype & 4{,}096 & 4.8 & $-0.24$ & $+2{,}261$ & $+0.5$ & $-0.04$\\
KDD Cup 99 & 256 & 4.1 & $+0.39$ & $+22$ & $-62$ & $-70$\\
KDD Cup 99 & 1{,}024 & 4.0 & $-20.80$ & $+29$ & $-34$ & $-52$\\
KDD Cup 99 & 4{,}096 & 3.2$^\ast$ & $-1.95$ & $+6$ & $-8$ & $-27$\\
Shuttle & 256 & 3.5 & $-1.56$ & $+185$ & $+2.1$ & $-5.6$\\
Shuttle & 1{,}024 & 2.7$^\ast$ & $+0.39$ & $+58$ & $+0.8$ & $-0.7$\\
\bottomrule
\end{tabular}
\end{table}

\paragraph{Cost-based revival on the tabular data.} We ran the library's cost-based revival
(commit 6074b69e) on the same configurations, through the library's own training routine. The
registered control had two parts. Without revival the newer code and the release agree exactly,
and mass-based revival raises the test error on this code path too, in every configuration. The
control also required agreement with our earlier runs across code paths, within the tolerance
taken from DEEP1M, and this failed, by 0.15 to 9\,\% in training error. The registered protocol
therefore excluded an interpretation of this comparison. After seeing the results, we waived
the cross-code-path requirement because the revival arms themselves share one code path.
The following comparisons are exploratory.

On Shuttle and KDD Cup~99 cost-based revival lowers the test error by 46 to 79\,\% against the
same code without revival (medians over five seeds). On that code path, mass-based revival
raises it by 19 to 227\,\%. In each of the five configurations of these two sets,
cost-based revival also ends with more starved clusters than the same code without revival:
14 to 42\,\% of $k$ against 0.8 to 16\,\% (medians over five seeds). No prediction was
registered for this quantity. On Covertype cost-based revival raises the test error by factors
of 6.7, 12 and 16 at $k = 256$,
$1{,}024$ and $4{,}096$, about as much as mass-based revival; at the two larger $k$ at least
one seed shows no increase relative to the no-revival control. The predicted ordering, closer
to no revival than to mass-based revival, is observed on two data sets and fails on the third.

The comparison with \HK{} uses different code paths and remains descriptive. Cost-based
revival has test error 39 to 77\,\% below that of \HK{} on Shuttle and KDD
Cup~99 and several times above it on Covertype. With the rule of commit b14b3d69
(Section~\ref{sec:followups}) the runs change only on KDD Cup~99, at $k = 256$ in every seed
and at $k = 1{,}024$ in one, and no direction changes: at $k = 256$ the test error falls by
71\,\% in place of 69\,\%.

\section{How deep are the minima? A persistence bound}\label{sec:depth}

The previous experiments compare the final codebooks produced by the training methods.
Here we ask how far the training loss must rise along a continuous path from one of these
codebooks to a codebook of lower loss. We derive a certificate that places an upper bound
on this rise, validate it on one-dimensional toy data, and apply it to DEEP1M at the setting
of Section~\ref{sec:experiments}. The certificate establishes that such a path exists; it
does not establish that the training algorithm can follow it. For a general endpoint, the
result concerns the path from that codebook. A persistence bound for a minimum additionally
requires identifying the endpoint, or a nearby codebook, as a local minimum.

\subsection{Sublevel sets of the \texorpdfstring{$k$}{k}-means loss}\label{sec:sublevel}

For a fixed training set, let $F(C) = \frac1n\sum_{i=1}^{n}\min_j \lVert x_i - c_j\rVert^2$
be the mean squared nearest-centroid distance of a codebook $C = \{c_1,\dots,c_k\}$.
The braces denote an unordered multiset: coincident positions are allowed and still count
as separate centroids, while relabelling does not create a different codebook. This space
is the quotient of the labelled centroid space by permutations. The sublevel set
$F_t = \{C : F(C) \le t\}$ contains all codebooks whose loss is no greater than the threshold.
As $t$ increases, connected components of $F_t$ appear at minima and merge. Their connectivity
describes which codebooks can be joined without exceeding a given loss level.

We define the \emph{escape depth}, denoted here by $\pers(m)$, of a strict local minimum $m$ as
\begin{equation}\label{eq:pers}
\pers(m) \;=\; \inf_{\gamma}\,\max_{s}\, F(\gamma(s)) \;-\; F(m),
\end{equation}
where the infimum is over continuous paths $\gamma$ from $m$ to codebooks of strictly lower
loss. For each path, the maximum gives its highest loss level; subtracting the starting loss
gives the required rise. Taking the infimum expresses how small that rise can be.
The value is infinity if no lower-loss codebook exists. If the minima have distinct loss
values, this escape depth is the length of the bar born at $m$ in the zero-dimensional
persistent homology of the filtration $(F_t)_t$ \citep{edelsbrunner2002topological}.

At a merger, the representative born at the lower loss survives. When minima share a
loss value, an ordering among representatives born at that level
determines which one survives their merger. The bar assigned to $m$ may then end when its
component joins one born at the same value, before reaching any strictly lower value.
Its length remains bounded above by \eqref{eq:pers}. Thus an upper bound on escape depth
also bounds the associated bar length, including in the presence of ties. The merge tree
records how components merge; its barcode records their birth and death levels without
retaining all of that branching information.

Escape depth is a geometric quantity defined through continuous paths in codebook space.
Related depths enter convergence conditions for finite-state simulated annealing, under
assumptions on the allowed moves and cooling schedule \citep{hajek1988cooling}. Those results
do not establish escape rates for the training dynamics studied here.

To describe the sublevel sets, first work in the labelled centroid space, reusing the loss
and sublevel-set notation there. For an assignment $a$ of the rows to the centroids, let
$Q_a(C) = \frac1n\sum_i \lVert x_i - c_{a(i)}\rVert^2$ be the loss when that assignment is
held fixed. It is a convex quadratic in $C$. Nearest-centroid assignment minimises over
all assignments, so $F = \min_a Q_a$ and
\begin{equation}\label{eq:union}
F_t \;=\; \bigcup_a \,\{Q_a \le t\}
\end{equation}
is a finite union of convex sets. A codebook belongs to this union precisely when at least
one assignment has loss at or below the threshold.

The nonempty sets in this union are ellipsoids, possibly degenerate, or cylinders.
The cylinder case occurs when $a$ leaves a centroid without rows: $Q_a$ is then independent
of that centroid's position. Two cover members first meet at the
level $e(a,a') = \min_C \max\bigl(Q_a(C), Q_{a'}(C)\bigr)$. The maximum requires both losses
to lie at or below the same threshold, and the minimum finds the lowest threshold for which this
is possible. Convex duality expresses the meeting level as a concave maximisation in one
variable, the mixing coefficient of the two quadratics. For each coefficient, their weighted
sum can be minimised explicitly over the centroid positions.

The connected components of $F_t$ in the labelled space can therefore be read from a graph.
Its vertices are the assignments with $\min Q_a \le t$, and its edges join pairs with
$e(a,a') \le t$. Each vertex represents a nonempty convex cover member, and each edge an
overlap between two members. Passing to unordered codebooks identifies assignments that
differ only by centroid permutations. The meeting level between two resulting vertices is
the least level among their labelled representatives. The zero-dimensional persistence of
interest is thus that of the graph after this identification.

In one dimension, every unordered codebook can be represented by its centroids in
nondecreasing order. This ordered region is the centroid chamber. Nearest-centroid
assignments can be chosen as contiguous partitions of the sorted rows, including empty blocks, with a
consistent monotone convention for ties. Intersecting the quadratic sublevel sets with the
chamber gives a convex cover. To recover its connectivity, it suffices to join partitions
that differ by one row moved across one boundary. At fixed ordered centroid positions,
boundary-row transfers can convert any contiguous assignment to a nearest-centroid
assignment without increasing its quadratic cost. Any overlap between cover members can
therefore be represented by a sequence of these adjacent partitions at the same level.

For adjacent partitions, the meeting level is attainable with ordered centroids. The moved
boundary row separates the supports of the two affected clusters, and unused centroids can
be placed in order. The resulting finite graph represents the barcode without discretising
centroid space. Its numerical implementation agrees with a brute-force grid computation on
six small data sets, up to the resolution of the grid. This agreement checks the numerical
implementation; it is separate from the connectivity argument above. At the embedding
scale the graph is far too large, so we instead exhibit paths that bound escape depth
from above.

\subsection{A delete--insert certificate}\label{sec:certificate}

The key observation is that the remaining centroids provide a loss ceiling while one
centroid moves. For each training row, the nearest of those fixed centroids remains
available throughout the move. The loss is therefore bounded above by the loss computed
without the moving centroid. The actual path keeps the same number of centroids;
deletion is used only to calculate this ceiling.

Throughout this construction there are at least two centroids. For a codebook $C$ and a centroid
$j$ let $C\setminus j$ be the codebook with that occurrence of $c_j$ removed, and let
\begin{equation}\label{eq:delta}
\delta_j(C) \;=\; F(C\setminus j) - F(C) \;=\; \frac1n \sum_{i\,:\,a(i)=j}
\Bigl(\lVert x_i - c_{a_2(i)}\rVert^2 - \lVert x_i - c_j\rVert^2\Bigr) \;\ge\; 0
\end{equation}
be the \emph{deletion cost} of $j$. Only rows assigned to the removed centroid contribute:
their squared distances change from the nearest to the second-nearest centroid. Here $a(i)$ and
$a_2(i)$ denote the nearest and second-nearest centroid indices for row $i$. They are distinct
indices even when their positions coincide, and we use a fixed convention for ties.
For the Lloyd steps used below, each nonempty cluster's centroid is
replaced by the mean of its assigned rows; empty clusters retain their centroids.

\begin{lemma}\label{lem:di}
(i) Adding a centroid at any position does not raise $F$. Hence, while $c_j$ moves along any
continuous path and the other centroids stay, $F \le F(C) + \delta_j(C)$.
(ii) On the segment from $C$ to its Lloyd update, $F \le F(C)$.
\end{lemma}

\begin{proof}
(i) The minimum in $F$ is taken over one more centroid, and the moving codebook is
$C\setminus j$ with a centroid added. (ii) Let $a$ be the nearest-centroid assignment at $C$.
Then $F \le Q_a$ everywhere, $F(C) = Q_a(C)$, and $Q_a$ is convex with its minimum at the
Lloyd update, so it does not increase along the segment.
\end{proof}

\begin{proposition}\label{prop:cert}
Let $C_0, C_1, \dots, C_r$ be codebooks such that each $C_{s+1}$ is obtained from $C_s$ either
by moving one centroid $j_s$ or by a Lloyd update. Put $\ell_s = F(C_s) + \delta_{j_s}(C_s)$
for a move, $\ell_s = F(C_s)$ for a Lloyd update, and $b = \max_s \ell_s - F(C_0)$. Then $C_0$
and $C_r$ lie in one connected component of the sublevel set at level $F(C_0)+b$.
Consequently, if $F(C_r) < F(C_0)$:
\begin{enumerate}[label=(\alph*),leftmargin=*,itemsep=1pt,topsep=2pt]
\item if $C_0$ is a strict local minimum, $\pers(C_0) \le b$;
\item every strict local minimum $m$ of that component with $F(m) > F(C_r)$ has
$\pers(m) \le F(C_0) + b - F(m)$.
\end{enumerate}
\end{proposition}

\begin{proof}
By Lemma~\ref{lem:di} each step is a path from $C_s$ to $C_{s+1}$ inside the sublevel set at
level $\ell_s$, and the concatenation joins $C_0$ to $C_r$ below $F(C_0)+b$. The two bounds
follow from \eqref{eq:pers}.
\end{proof}

In Proposition~\ref{prop:cert}, persistence is understood through the escape-depth definition
\eqref{eq:pers}. The same inequalities bound the associated bar lengths: a bar can end earlier
when equal-valued minima merge, but it cannot outlast the escape-depth bound.

We call $b$ the \emph{certified barrier} of the path and $\Delta = F(C_0) - F(C_r)$ its
\emph{depth}. The barrier bounds the largest loss increase along the constructed path; it
need not be attained and need not be the smallest possible barrier. Here path depth means
the loss reduction at the endpoint, whereas escape depth measures the rise needed to reach
a better codebook. The achieved endpoint reduction is a lower bound on the improvement
reachable at the certified level. A rise of $b$ suffices to reach a codebook whose loss is
$\Delta$ lower; a smaller rise may suffice, and a longer path may lead lower.

The convex-cover description in \eqref{eq:union} gives another interpretation of
Lemma~\ref{lem:di}(i). Use an assignment that leaves centroid $j$ unused. Its quadratic is
constant in the moving centroid's position, while the actual nearest-centroid loss $F$
can vary below that ceiling. For a starved centroid, $\delta_j$ contains few contributions,
but their magnitudes still depend on the distances to alternative centroids. Small occupancy
can therefore make deletion inexpensive without guaranteeing it. An empty centroid has
zero deletion cost.

\paragraph{The chain used at scale.} From a codebook $C_0$ we build such a sequence in rounds.
A round ranks donor clusters by decreasing \emph{split gain} and candidate centroids by
increasing deletion cost, restricting the latter to $\delta_j \le \theta F(C_0)$. An
admissible pair is selected only while the gain exceeds the cost. To compute a donor's split
gain, two centroids are placed along its principal axis and refined by ten Lloyd iterations
on its rows, as in the audit of \citet{aryan2026pisces}. The gain is the resulting decrease
in the donor's sum of squares, divided by the total number of training rows.

Each selected candidate moves to one of the donor's two child positions. The donor itself
stays in place until the two Lloyd iterations that close the round. The two-centroid split
gain is therefore a selection criterion; it is not the immediate gain from inserting a
single child.

Each donor and target is used at most once. A donor and its target cannot be
adjacent, where adjacency means that a row assigned to one has the other as its second-nearest
centroid. No deleted centroid may be the second-nearest centroid of a row assigned to another
deleted centroid. These exclusions make the cost of jointly deleting the selected candidates
equal to the sum of their individual deletion costs.

The thresholds are $\theta = 10^{-7}, 10^{-6}, \dots, 10^{-3}$
in turn, with at most five rounds each. The level $\ell_s$ of every single move is computed
in double precision. The inequalities of Lemma~\ref{lem:di} are checked in every round to
$10^{-9}F$. A round is accepted only if its final loss is below its starting loss. Otherwise,
the number of pairs is halved and the round retried. The control applies the same number of
Lloyd iterations to $C_0$ without any relocation.

The separate single-move search used below tests centroids in ascending deletion cost,
pairing each with an admissible donor of largest split gain. At the embedding scale it
considers at most 50 deletion candidates and searches among the 200 donors of largest gain.
The donor is retained, and the candidate moves to the child position that most reduces the
loss of the donor's rows. The search accepts the first move whose resulting codebook has
lower loss. The reported first-move cost is the cost found by this procedure; global
optimality over all reinsertions is not established.

The comparison of a removal cost with a split gain is also the criterion of cost-based revival
\citep{cabannes2026costrevival} and of the net-gain rule \citep{weiss2026revive}, which
estimate both quantities during training. Here the calculation is made after training,
using the current assignments to evaluate deletion costs and the realised gains of the
specified splits. The split procedure does not certify an optimal two-centroid split.
The purpose of these moves is to measure available paths; they are not evaluated as a new
training method.

\subsection{Validation on exact merge trees}\label{sec:toy}

The one-dimensional construction of Section~\ref{sec:sublevel} lets us compare the certificate
with the exact barcode. We tested it in 3{,}113 cases: $k = 3$ with 600 points on 400 data
sets and $k = 5$ with 60 points on 60 data sets. Each case applies the certificate to a
starting codebook, either a Lloyd endpoint or a selected spurious minimum of the exact tree.
The selected minima had no empty cluster and a finite bar of length at least one thousandth
of its birth loss. The toy protocol used its own deletion thresholds, scaled to the smaller
data sets.

For every chain, its start and endpoint lay in the same component at the certified loss
level. For a selected spurious minimum, whenever the single-move search found a profitable
move, the persistence read from the barcode did not exceed that move's deletion cost.
Neither check produced a violation in the cases examined.

The bounds are conservative. Among the 630 chains with at least one accepted move, we
compared the exact rise needed to connect the endpoints with the certified barrier.
The ratio of that rise to the barrier had median 14\,\% ($k=3$) and 20\,\% ($k=5$).
For the selected spurious minima with a profitable single-move certificate, we also
computed the ratio of exact barcode persistence to the single-move bound. Its medians
in the two settings ranged from 6 to 7\,\%.

An initial test with $k = 3$ produced accepted moves on only 3 of 40 data sets. We expanded
the toy validation before the run at scale to exercise the chain more often. These checks
compare the certificate with the finite graph construction; they do not establish its
quantitative tightness on embeddings.

\subsection{Results on DEEP1M}\label{sec:depthresults}

\begin{table}[t]
\centering\small
\caption{DEEP1M, $k = 16{,}384$, seeds 1--5; each method's final codebook after 20 further
Lloyd iterations ($C_0$). Error: $F(C_0)$. First move: deletion cost accepted by the separate
single-move search and rows of the cluster it deletes. Barrier: certified upper bound on the
largest path increase above $F(C_0)$, median (largest). Costs and barriers are in units of
$10^{-7}F(C_0)$, in which the term of one median row in \eqref{eq:delta} is 1.4 and the mean
error of one cluster, $F/k$, is 610. Depth: relative training-loss reduction from $C_0$ to the
path endpoint. Lloyd: relative reduction from the same number of Lloyd iterations without
moves. Aux.: relative error change from start to end on the 100{,}000 auxiliary rows; negative
values indicate improvement. Medians over the seeds, with ranges where shown.}
\label{tab:depth}
\setlength{\tabcolsep}{4pt}
\begin{tabular}{@{}lrrrrrrr@{}}
\toprule
 & & \multicolumn{2}{c}{first move} & & \multicolumn{3}{c}{along the path (\%)}\\
\cmidrule(lr){3-4}\cmidrule(l){6-8}
method & error & cost & rows & barrier & depth & Lloyd & aux.\\
\midrule
\NC{}, no revival & 0.36956 & 0.93 & 1 & 0.93 (2.2) & 3.16 (3.10--3.20) & 0.016 & $-2.30$\\
Lloyd, 25 iterations & 0.36190 & 6.2 & 29 & 6.2 (7.7) & 0.60 (0.58--0.63) & 0.004 & $-0.45$\\
\NC{} (e-means) & 0.35943 & 4.7 & 22 & 77 (745) & 0.28 (0.25--0.28) & 0.003 & $-0.16$\\
\HK{}, no revival & 0.35879 & 8.0 & 52 & 1{,}070 (1{,}250) & 0.16 (0.15--0.16) & 0.002 & $-0.12$\\
h-means & 0.35846 & 36.9 & 23 & 1{,}440 (1{,}570) & 0.11 (0.10--0.11) & 0.001 & $-0.11$\\
PISCES & 0.35821 & 12.8 & 77 & 1{,}210 (1{,}320) & 0.064 (0.061--0.073) & 0.001 & $-0.025$\\
Hartigan, 25 passes & 0.35603 & 7.4 & 55 & 7.4 (9.3) & 0.086 (0.078--0.097) & 0 & $-0.077$\\
\bottomrule
\end{tabular}
\end{table}

\begin{figure}[t]
\centering
\begin{tikzpicture}
\begin{axis}[
  width=0.86\linewidth, height=7.6cm,
  xmode=log, ymode=log,
  xlabel={depth $\Delta / F(C_0)$ (\%)},
  ylabel={barrier $b / F(C_0)$},
  xmin=0.025, xmax=6, ymin=2e-8, ymax=1e-1,
  xtick={0.05,0.1,0.2,0.5,1,2,5}, xticklabels={0.05,0.1,0.2,0.5,1,2,5},
  ymajorgrids, grid style={draw=gridc, line width=0.4pt},
  axis line style={draw=axisc}, tick style={draw=axisc},
  tick label style={font=\footnotesize}, label style={font=\small},
  clip=false,
  every axis plot/.append style={only marks, mark size=2.1pt,
                                 mark options={draw=white, line width=0.3pt}},
]
\draw[axisc, line width=0.5pt, dashed] (axis cs:0.025,6.1e-5) -- (axis cs:6,6.1e-5);
\node[font=\scriptsize, text=black!70, anchor=south east] at (axis cs:6,6.1e-5)
  {mean error of one cluster, $F/k$};
\draw[axisc, line width=0.5pt, dashed] (axis cs:0.025,1.36e-7) -- (axis cs:6,1.36e-7);
\node[font=\scriptsize, text=black!70, anchor=south] at (axis cs:1.3,1.36e-7)
  {term of one median row};
\draw[axisc, line width=0.5pt] (axis cs:0.025,2.5e-4) --
  node[sloped, above, pos=0.62, font=\scriptsize, text=black!70] {barrier $=$ depth}
  (axis cs:6,6e-2);
\fill[black!6] (axis cs:0.236,2.2e-7) rectangle (axis cs:0.300,1.0e-4);
\addplot[color=cA, mark=*] coordinates
 {(3.111,9.306e-08) (3.198,8.347e-08) (3.171,6.478e-08) (3.158,9.256e-08) (3.099,2.235e-07)
  (0.6038,5.442e-07) (0.6316,6.170e-07) (0.5990,4.896e-07) (0.6307,6.567e-07) (0.5760,7.699e-07)
  (0.2781,8.807e-06) (0.2800,2.968e-07) (0.2810,7.667e-06) (0.2801,4.668e-07) (0.2533,7.452e-05)
  (0.1562,8.765e-05) (0.1582,8.288e-05) (0.1594,1.251e-04) (0.1604,1.071e-04) (0.1464,1.205e-04)
  (0.06634,1.061e-04) (0.06287,1.078e-04) (0.07342,1.229e-04) (0.06425,1.206e-04) (0.06065,1.318e-04)
  (0.1029,1.496e-04) (0.1091,1.441e-04) (0.1146,1.339e-04) (0.1113,1.567e-04) (0.1082,1.445e-04)};
\addplot[color=cB, mark=diamond*, mark size=2.9pt] coordinates
 {(0.08374,7.345e-07) (0.08593,9.343e-07) (0.09714,7.426e-07) (0.08984,7.332e-07) (0.07800,8.560e-07)};
\node[font=\footnotesize, anchor=south] at (axis cs:3.15,3.6e-7) {\NC{}, no revival};
\node[font=\footnotesize, anchor=south] at (axis cs:0.605,1.25e-6) {Lloyd};
\node[font=\footnotesize, anchor=east] at (axis cs:0.226,6.0e-6) {e-means};
\node[font=\footnotesize, anchor=south west] at (axis cs:0.148,1.9e-4) {\HK{}};
\node[font=\footnotesize, anchor=south east] at (axis cs:0.122,2.1e-4) {h-means};
\node[font=\footnotesize, anchor=east] at (axis cs:0.056,1.18e-4) {PISCES};
\node[font=\footnotesize, anchor=north] at (axis cs:0.087,5.2e-7) {Hartigan};
\end{axis}
\end{tikzpicture}
\caption{Certified barrier against endpoint loss reduction, one point per Lloyd-refined codebook
(DEEP1M, $k = 16{,}384$, seven methods, five seeds). Every point lies below the line on which
the barrier would equal the depth, by a factor of at least 4.6. Diamonds: Hartigan endpoints,
whose nearby cluster-mean codebooks are identified numerically as strict local minima. The
barriers bound their escape depths and persistence as detailed in the text; the other endpoints
are not certified minima.}
\label{fig:depth}
\end{figure}
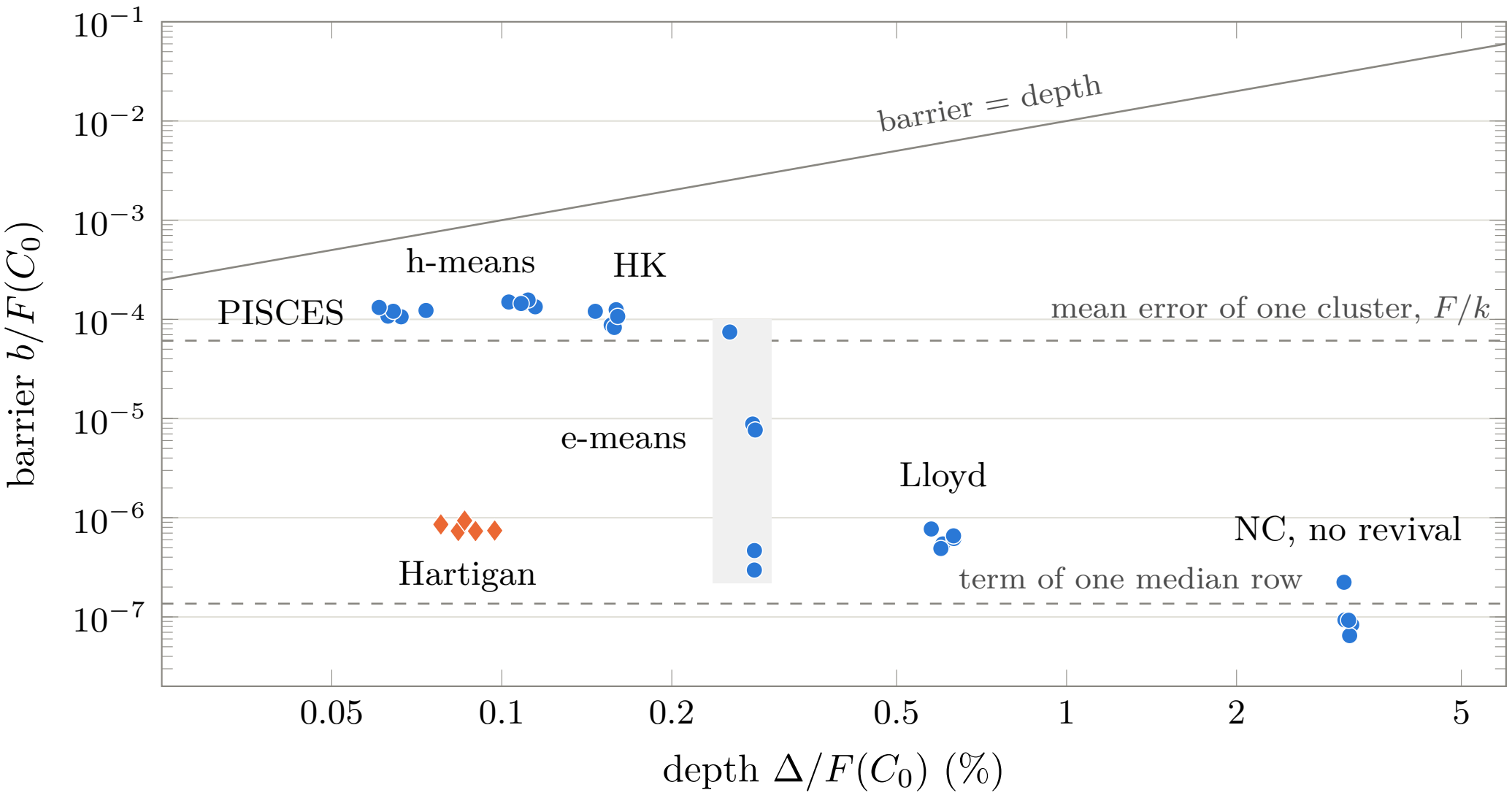

\paragraph{Set-up.} We use seven codebooks per seed, for seeds 1 to 5, from the runs of
Sections~\ref{sec:hk}--\ref{sec:others}: Lloyd's algorithm at 25 iterations, \NC{} without
revival, e-means, \HK{} without revival, Hartigan's exact algorithm at 25 passes, PISCES and
h-means. Each codebook is first refined by 20 Lloyd iterations. We denote the result by $C_0$
and use it as the starting point of the certified path.

The run also processed the 35 codebooks without this refinement. Across both versions,
it comprises 735 rounds and 73{,}477 moves, the largest round moving 4{,}705 centroids.
All certificate checks passed, and no round had to be undone.

The assignment procedure selects four candidate centroids per row in single precision and
reranks their distances in double precision. We checked its resolution on the Lloyd codebook
from seed 1 after 20 further iterations. For this codebook, it agrees with a full
double-precision assignment on every row. A repeated Lloyd step reproduces the loss to
$10^{-13}F$, compared with a smallest reported barrier of $6.5\times10^{-8}F$.

Two reference scales help interpret the results. The term of one median row in
\eqref{eq:delta} is $1.4\times10^{-7}F$, and the mean error of one cluster, $F/k$, is
$6.1\times10^{-5}F$. Both express loss contributions, rather than distances between codebooks.

\paragraph{The barriers are small.} The reported barrier bounds the largest loss increase
along the constructed path. For the Lloyd-refined codebooks, every constructed path stays
within $1.6\times10^{-4}F$
above its start, which is 2.6 times the mean error of one cluster (Table~\ref{tab:depth},
Figure~\ref{fig:depth}). For Lloyd's algorithm, \NC{} without revival and Hartigan's
algorithm, the highest certified level is reached at the first move and is at most
$9.4\times10^{-7}F$ above the start. This is equivalent to the terms of seven median rows,
or 1.5\,\% of the mean error of one cluster. For comparison,
the training errors of the seven methods differ by 0.07 to 3.8\,\%.

\paragraph{Loss reduction along certified paths.} The paths end at training losses 0.06 to
3.2\,\% below their starts. The same number of Lloyd iterations without relocation reduces
loss by at most 0.018\,\%. Continued Lloyd refinement therefore does not reproduce the gain
of relocation followed by refinement. The control does not separate the two contributions
additively, since the Lloyd updates act on different codebooks after relocation.

These reductions are comparable to the training-error gaps between methods. From the
codebook of Lloyd's algorithm, the path closes 89\,\% (83 to 92) of the loss gap to the
e-means starting codebook. From the codebook of \NC{} without revival, after about 5{,}000 moves,
the path ends 0.42\,\% below the e-means starting codebook in training error and 0.21\,\%
on the auxiliary rows. This last comparison is descriptive: it was not registered, the
computational costs are not matched, and it does not establish a competitive training
method. It shows that the constructed path can recover the observed loss deficit.

The error on the auxiliary rows is lower at the endpoint of every path, by 0.018 to
2.3\,\%. Monotonic improvement along the paths is not established. The codebooks tested
without the 20 Lloyd iterations give nearly the same endpoint reductions after subtracting
the loss decrease from the Lloyd-only control.

\paragraph{A persistence bound for Hartigan's minima.} All clusters in Hartigan's codebooks
are nonempty. We computed their means in double precision and checked assignments after
rounding the means to single precision. This evaluated Lloyd update of $C_0$ leaves every
row in its original cluster. The smallest gap between a row's two nearest squared distances
is $5\times10^{-6}$, compared with a mean squared distance of 0.36.

With nonempty clusters, the exact cluster-mean codebook is a strict local minimum of $F$
provided it retains these strict assignments. The assignment then remains unchanged in a
neighbourhood of the means, and the active quadratic has a strict minimum there. The
floating-point checks support this identification of the nearby minimum associated with
Hartigan's run; they are not an interval-arithmetic certificate of assignment stability
under rounding.

The evaluated update lies $3\times10^{-14}F$ below $C_0$. Under this numerically supported
identification, Proposition~\ref{prop:cert}(b), including the small loss difference, bounds
the minimum's escape depth and associated bar length below $9.4\times10^{-7}F$ in each of
the five seeds. At this certified level, the minimum is joined to codebooks 0.078 to
0.097\,\% lower, which is 13 to 16 times the mean error of one cluster.

The other codebooks have not been verified as minima: 50 to 674 rows change cluster at the
next Lloyd update. For a minimum in the certified component whose loss lies between the
starting and final losses, the bound also contains the loss decrease from $C_0$ to that minimum, for which we have no
sufficiently small upper bound. A small path barrier alone therefore does not yield a
comparably small persistence bound for these minima. This fixed-point check was made after
the main certificate run, with its prediction written before the check.

\paragraph{Order of the methods.} The endpoint reductions follow the predicted order for
five methods: \NC{} without revival, Lloyd, e-means, \HK{}, Hartigan. Across these methods,
lower starting training error is accompanied by a smaller further reduction along the path.
This agrees with the ordering suggested by the split--merge counts of
Section~\ref{sec:twobytwo}. PISCES does not fit this order: its path achieves a smaller
reduction than Hartigan's, although Hartigan starts with lower error.

\paragraph{Occupancy and deletion cost in Lloyd-refined codebooks.} We had expected the
move found by the single-move search from the codebooks of \HK{} and Hartigan's algorithm,
which have no starved cluster, to cost at least three times that from Lloyd's. The observed
ratios are 1.3 and 1.2, respectively.

We had also expected the cluster deleted by that move to be among the 1\,\% smallest. This
holds in 8 of 35 codebooks, including the five of \NC{} without revival, where the cluster
contains a single row. For the other methods, the deleted cluster contains 22 to 77 rows in
the median, compared with a mean cluster size of 61. Its low deletion cost therefore reflects
small reassignment penalties rather than consistently small occupancy. In these endpoint
measurements, mass does not reliably identify inexpensive deletions once starvation is
absent, supporting the motivation for cost-based revival. Where the runs contain starved
clusters, their small mass does identify inexpensive candidates.

\paragraph{Barrier dependence on chain construction.} For \HK{}, PISCES and h-means the
barrier jumps to about $10^{-4}F$ at the threshold $\theta = 10^{-5}$. For e-means, in three
seeds of five, it rises to between $8\times10^{-6}$ and $7\times10^{-5}F$. At that threshold,
a round moves dozens to hundreds of centroids in succession before any Lloyd step. In
these rounds, the gain from inserting a child beside its retained donor is smaller than
the corresponding deletion cost. The level rises during the relocations, before the Lloyd
steps realise the split gains.

A chain with smaller rounds might certify a lower barrier; we have not tested this.
The reported barrier therefore depends on the construction of the chain. Differences
between these bounds do not establish corresponding differences in the minimum barriers
of the loss landscape.

\subsection{What the bound shows and what it does not}\label{sec:depthreading}

Every tested Lloyd-refined codebook admits a path to a lower-loss codebook with a small
certified loss increase. Across these paths, the certified upper bounds on the loss increase
range from $6\times10^{-8}$ to $1.6\times10^{-4}$ of the starting loss. The endpoint reductions
are comparable to the loss gaps between methods. For the numerically identified Hartigan
minima, the certificates also bound escape depth and the associated bar length, with the
loss correction and numerical qualification described above. The other starting codebooks have not been certified as
minima.

The Introduction recalls an account in which noise helps e-means leave minima that trap
Lloyd's algorithm. Our results suggest separating the loss increase needed for escape from
access to suitable relocation directions. A centroid can move to a distant cell while its
deletion-cost ceiling stays unchanged, provided the other centroids remain fixed. Our
interpretation is that finding such directions may be difficult even when the available
path requires little loss increase. The certificate does not establish whether local
stochastic updates find or traverse these paths, or how long this would take. Revival
explicitly relocates centroids and is compatible with this geometric interpretation.

The certificate supplies upper bounds. It cannot establish that a minimum is deep or that
one method reaches deeper minima than another. On the toy data, the reported median ratios
for the selected chains and minima indicate overestimation by factors of roughly five to
twenty. These toy comparisons do not
determine the tightness of the bounds on embeddings.

Nor does the certificate show that e-means or \HK{} follow the constructed paths.
Interpreting revival under noise as a sequence of cheap delete--insert moves remains a
hypothesis (Section~\ref{sec:twobytwo}). The prediction that the deleted clusters would
consistently be among the smallest failed. The single-move search often found inexpensive profitable moves
involving clusters of ordinary size. These observations concern refined endpoints; they do
not identify revival moves during training.

At the embedding scale, the present evidence supports an escape-depth and bar-length bound
for numerically identified minima only for Hartigan's algorithm. The certificate does not
determine exact persistence, identify a global minimum, or count the minima. The
embedding-scale geometric bounds concern one data set, one $k$ and the training error. The
auxiliary endpoint comparisons do not extend the path certificate to held-out loss.

\section{Discussion and limitations}\label{sec:discussion}

\paragraph{Evidence for the proposed mechanism.} The averaging-bias model connects a
centroid's effective sample size to its assignment probability and hence to its future
occupancy. Under its assumptions, a poorly averaged centroid can lose assignments and remain
poorly averaged. The sampling and window controls support this account of the excess
starvation over Lloyd's algorithm in the tested protocols. On DEEP1M, much of that starvation
originates in centroids assigned a single row at the first update. Low occupancy alone does
not establish that a centroid is geometrically redundant. This distinction matters for
criticisms of mass-based revival on data with small isolated groups \citep{weiss2026small}.

Noisy counts are already recognised as an unreliable early signal
\citep{aryan2026pisces,weiss2026revive}. In our reference DEEP1M runs, 87\,\% of the clusters
revived at the first mass-based check had received one row or none in the first batch.
The second version of the e-means paper reports that revivals under its cost-based rule also
concentrate at the start of training: a median of 59\,\% of them at the first check and 92\,\%
in the first three, in single-epoch runs on four sets of $10^7$ rows
\citep[Appendix~J]{bessa2026emeans}.
Removing the cold start in the tested initialisation reduces starvation without eliminating
it: 8.7\,\% of the clusters still starve at the recipe's averaging window. Across SIFT1M, DEEP1M and
SPACEV-1M, excess starvation follows the ordering of estimated effective dimension. This is
consistent with the model, but neither identifies dimension as the sole cause nor establishes
a universal threshold in dimension.

\paragraph{Open explanatory questions.} The proposed account does not explain why sampling
noise combined with revival can yield lower loss than Lloyd's algorithm. It also leaves open
how the critical window depends on $D$ across distributions. PISCES and the decayed-count
variant reach lower held-out error than \HK{} at equal or higher training error. Their more
balanced partitions offer a possible explanation, which we have not tested. Cost-based
revival also reaches lower training and held-out error than \HK{} on DEEP1M and SPACEV-1M.
On SIFT1M, the median relative differences are within 0.1\,\%.

Section~\ref{sec:depth} narrows the question about noise without answering it. The paths
from Lloyd's refined endpoints have a median certified loss increase corresponding to the
terms of about five median rows and a median loss reduction of 0.6\,\%. These paths were
constructed after training. Their small certified increases do not establish that the
training dynamics can find or traverse them.

\paragraph{Starvation and the landscape.} The two parts of the paper meet in the deletion
cost. Low occupancy reduces the number of terms in this cost. Each term measures the extra
squared distance incurred when a row uses its next-best centroid. In the tested \NC{}
codebooks without revival, starvation leaves inexpensive deletion candidates: the refined
codebooks are joined, below a certified barrier smaller than the term of two median rows,
to codebooks 3\,\% lower. Mass-based revival also relocates low-count centroids, so these
paths suggest a geometric interpretation of its role without identifying its actual training
trajectory. The weighted rule leaves no endpoint starvation at the reference setting; the
few exceptions at the largest scale are reported above. Among the refined endpoints,
inexpensive deletions also occur for clusters of ordinary size whose rows have low-cost
alternative assignments. A removal-cost estimate measures this reassignment penalty without
relying on small occupancy alone.

The evaluated cost-based revival uses such an estimate. It reaches lower loss than
mass-based revival on the three embedding sets and than the weighted rule on two of them
(Section~\ref{sec:others}). In the exploratory tabular comparisons, it lowers test error
on Shuttle and KDD Cup~99 and raises it on Covertype, relative to the no-revival control on
the same code path (Section~\ref{sec:lowd}). The mixed tabular outcomes limit this
interpretation. These cost-based codebooks have not been evaluated with the certificate.

The tabular results also separate occupancy from quantisation quality. In the reported
comparisons on Shuttle and KDD Cup~99, lower test error under cost-based revival coexists
with a higher fraction of starved clusters than in the no-revival control. The starvation
threshold measures occupancy relative to mean cluster size. Interpreting low occupancy as
a failure therefore also requires considering the loss and the geometry of the data.

\paragraph{Limitations.}
\begin{itemize}[leftmargin=*,itemsep=1pt,topsep=2pt]
\item The three embedding data sets share one reference size ($n = 10^6$, $k = 16{,}384$).
Experiments with larger $k$, the decomposition of the rule, comparisons with PISCES and
h-means, and the bounds of Section~\ref{sec:depth} are limited to DEEP. The three sets give
a descriptive ordering in $D$ without isolating its effect from other geometric differences.
The held-out rows of SPACEV-1M differ from those of the e-means paper. All evaluations use
fixed vectors; transfer to jointly learned codebooks or downstream tasks has not been tested.

\item The gains are small relative changes in quantisation error. At the reference DEEP
setting, e-means with the mass-based revival of its first version has training error 0.4\,\% below Lloyd
at three epochs. Relative to e-means, \HK{} gains a further 0.3\,\% in training and 0.1\,\%
in held-out error. The weighted rule also omits a revival step and its associated threshold
and split rule, while avoiding the damage observed with mass-based revival in the tabular
controls. These comparisons do not establish general superiority over revival methods.

\item The experiments do not establish a training-time advantage. In our laptop-GPU
implementation, an update with weighted assignment costs 20\,\% more than an update with
nearest-centroid assignment on the same code path. The library's optimised nearest-centroid
implementation runs these updates three times faster than ours. These are measurements of
particular implementations, not comparisons at matched total training time.

\item GPU runs with revival need not repeat bit for bit. In the repeated runs with
mass-based revival examined here, two executions of a seed differ by up to 0.013\,\% in
training error and 0.27\,\% on the
5{,}000 test rows. Comparisons of held-out error below 0.3\,\% are therefore interpreted
descriptively, using the auxiliary rows and the paired seed results as additional evidence.
These checks do not by themselves establish statistical significance or equivalence.

Some runs without revival were also not exactly repeatable. On the laptop, repeated executions
of seed~1 of \NC{} without revival ended in one of two outcomes, 0.0002\,\% apart in training
error, 0.07\,\% apart on the 5{,}000 test rows and 6 starved clusters apart.

On a Jetson AGX Orin (Data and code), two executions with all 12 processor cores online
agreed to nine digits. A third, in the 30\,W power mode with 8 cores online, ended
0.05\,\% higher in training error and with 81 more starved clusters. This comparison changes the
power configuration as well as the number of online cores, so these runs do not isolate
the source of the difference.

\item The estimate of $D$ depends on the estimator and on the minimum cluster size
(31 to 44 on DEEP1M). This range combines estimates on different cluster subsets and is
not a confidence interval. The experiments do not establish a universal starvation
criterion based only on dimension.

\item Cancellation of the expected sample-size effect requires averaging over both the
centroid estimate and an independent row from the same fixed population, with weights
independent of the observations (Section~\ref{sec:mechanism}). Under adaptive assignment,
a row that is new to a centroid need not satisfy these assumptions. Data reuse introduces
further dependence. The identity does not establish unbiasedness of the full algorithm or
empirical optimality of weighting by effective sample size. With many passes, Hartigan's
exact algorithm reaches lower loss than the weighted rule in the reported DEEP comparison
(Table~\ref{tab:decompose}). Matching data passes does not match computational costs.

\item The bounds of Section~\ref{sec:depth} are one-sided and depend on the constructed
chain. The certified barrier of about $10^{-4}F$ found for three methods may reflect the
size of the rounds. For general endpoints, the certificate establishes a path bound.
Escape-depth and persistence bounds for the nearby Hartigan minima additionally rely on
the numerical identification qualified in that section; assignment stability under rounding
has not been certified rigorously. This check followed the certificate run, with its
prediction specified before the check. The embedding-scale geometric bounds concern one
data set, one $k$ and training error. They do not bound escape times under the training dynamics.

\item Cost-based revival was evaluated from two pinned commits of Faiss's main branch,
outside the installed release, using the full-precision GPU class and five seeds per
configuration. The implementation also changes the split procedure, so the comparison
does not isolate the removal criterion. Per-check revival counts were not recorded.
A run driven through the library's public loop does not reproduce its training routine
exactly when revival is enabled, so we did not instrument that loop. Without these counts,
we cannot quantify how often revival
acts on the single-row centroids created by the first update. On the tabular data, the
registered control failed on a comparison across code paths. We waived this requirement
after seeing the results (Section~\ref{sec:lowd}). Cost-based revival was not combined
with the weighted rule.

\item The tabular controls use feature standardisation computed before the train/test split,
including held-out features. Their results therefore describe this preprocessing protocol
and do not constitute a strictly inductive evaluation. A few high-error rows dominate the
loss in some configurations. Geometrically isolated small groups need not correspond to
semantic classes, and the observed results do not establish general protection of rare classes.

\item Several predictions failed: the expected benefit of independent batches, the band
$D$ to $2D$ on synthetic mixtures, expectations of little change where excess starvation
is small, and the cost and size of the deletion selected by the single-move search in
Section~\ref{sec:depth}. The original tabular prediction of little absolute starvation also
failed. The excess-starvation criterion was added after the code test but before the main
runs; it supplements that failed prediction. These internally recorded protocols do not
constitute independent public preregistration. Error analyses carried out after the runs
are exploratory.

\item The code and the stored outputs are public, and the verification kit was rerun on four
machines (Data and code). These reruns use our code and our choices of data and settings.
Independent replication of the implementation and numerical results remains to be assessed.
\end{itemize}

\section{Conclusion}

The averaging-bias model describes how excess starvation can arise in moving-average
$k$-means. Under independent sampling from a fixed population, with weights independent of
the observations, centroids averaged from fewer points inflate expected squared distances.
A short averaging window can couple this disadvantage to low occupancy, creating feedback.
The sampling and window interventions support this mechanism in the tested protocols.
The first update accounts for much of the observed starvation in the reference DEEP runs.

Under these assumptions, Hartigan's factor with effective sample size cancels the sample-size
effect in expectation. The expectation averages over both an independent row and its centroid
estimate from the same population. Applying the weighting within the adaptive algorithm is
an empirically evaluated extension of this model.

At the reference setting on three embedding sets, the weighted rule leaves no starved
centroids without revival and lowers loss relative to e-means with its original mass-based
revival. Under nearest-centroid assignment without revival, the starved fractions follow
the ordering of estimated effective dimension, consistent with the proposed mechanism.
Loss gains persist on DEEP up to 262{,}144 centroids, although the largest configuration
retains a few starved centroids.
On the tabular data, the weighted rule avoids the damage observed with mass-based revival
under the specified preprocessing and evaluation protocol.

In exploratory tabular comparisons, cost-based revival lowers test error on Shuttle and
KDD Cup~99 and raises it on Covertype, relative to the no-revival control on the same code
path. On DEEP1M and SPACEV-1M, the evaluated cost-based revival reaches lower training and
held-out loss than the weighted rule. PISCES also reaches lower held-out loss on DEEP1M.
On SIFT1M, the median relative differences between the weighted rule and cost-based revival
are within 0.1\,\%. Whether weighting can complement these approaches, or match their
advantages without revival, remains open.

The delete--insert certificate complements these empirical findings with a geometric
result. On DEEP1M, the tested Lloyd-refined codebooks connect to lower-loss codebooks along
certified paths whose loss rises by at most $1.6\times10^{-4}$ of their starting loss, with
endpoint reductions comparable to the gaps between methods. Under the numerically supported
identification of the nearby Hartigan cluster-mean codebooks as strict local minima, the
associated zero-dimensional persistence bars are shorter than $10^{-6}$ of the loss. These certificates establish paths
with small loss increases, without determining their accessibility or traversal times under
the training dynamics. Complementary lower bounds on escape depth would help determine
how tight these certificates are.

\section*{Data and code}
The data are public: Deep1B \citep{babenko2016efficient}, SPACEV1B
\citep{simhadri2022results}, the SIFT1M set of \citet{jegou2011product}, and Covertype, KDD
Cup~99 and Shuttle from the UCI repository \citep{kelly2023uci}. The scripts state where each
file comes from, and for the embedding sets they check SHA-256 values or the fingerprints
published with e-means.

A public repository,
\url{https://github.com/davidemoronicnr/why-centroids-starve} (tag \texttt{v1.0}), holds the
code, the stored outputs from which the tables and the numbers of the abstract are
recomputed, and a verification kit. The kit has four tiers. Tier~0 recomputes every table and the numbers of the abstract from the stored
outputs and compares them with the source of this paper. Tier~1 tests, on small cases, the
recursion for the effective sample size, the identities of Section~\ref{sec:mechanism},
Lemma~\ref{lem:di} and the certificate of Section~\ref{sec:certificate}. It also runs the CPU
and the GPU implementation of the weighted rule from one start, reporting both results without
a pass mark, and compares the printed output of a self-test of our small-scale analysis code
with a stored copy. Tier~2 recomputes the central
comparison on a CPU, at reduced size, with a NumPy implementation that shares no code with
the GPU runs. Tier~3 reruns seed~1 of Lloyd's algorithm, of \NC{} without revival and of
\HK{} without revival on a GPU, at the size of the main experiments.

The kit was run on four machines: the laptop, from a clean copy; a Windows computer without
an NVIDIA GPU, by the second author (tiers~0 to~2); an NVIDIA Jetson AGX Orin, which differs
from the laptop in processor architecture, GPU and library versions; and an A100. Tier~2 gave
the same three training errors to six decimals on all four.

In every GPU run, on the laptop,
the Jetson and the A100, the four claims that tier~3 checks held: \NC{} without revival
starved at least 25\,\% of the clusters and \HK{} fewer than 0.1\,\%; the training error of
\HK{} was at least 0.6\,\% below that of Lloyd's algorithm, and that of \NC{} at least 2\,\%
above. Tier~3 also compares its numbers with those stored from the laptop, within
tolerances set from the differences found earlier between the laptop and an A100. This
comparison is reported apart from the four claims. One number fell outside its tolerance:
in every tier~3 run on the Jetson and the A100, the training error of Lloyd's algorithm was
lower than the laptop's by more than the 0.002\,\% allowed, at most by
0.0045\,\%. The reports record these comparisons as failed tolerance checks.

On the Jetson, the first two attempts stopped before computing because \texttt{curl}
was not installed, and the first complete run failed the last check of tier~1, which then
compared the two outputs character by character: two rounding residuals differed in their
second digit. That check now compares by content. The reports are in the repository, those of
failed runs included. These are reruns of our own code on machines we chose, not an
independent replication.

\section*{Declaration on the use of generative AI}
Generative AI tools were used under the authors' direction. Claude Code (Anthropic) assisted
with scripting, execution and analysis of the experiments, and Claude (Anthropic) with drafting
the manuscript from stored outputs. Codex (OpenAI) assisted with checking sources and revising
the manuscript, including its LaTeX source. The authors retain full responsibility for the
scientific content and the final manuscript.

\bibliographystyle{plainnat}
\bibliography{references}

\end{document}